\pdfoutput=1
\documentclass[letterpaper]{article}
\usepackage[preprint]{aaai2027}
\usepackage[hyphens]{url}
\usepackage{graphicx}
\usepackage{natbib}
\usepackage{caption}
\usepackage{booktabs}
\usepackage{multirow}

\usepackage{array}
\usepackage{listings}
\usepackage[most]{tcolorbox}


\newcommand{\checkitem}[1]{%
  \par\noindent\hangindent=0.9em\hangafter=1%
  \makebox[0.9em][l]{-}#1%
}

\definecolor{taskboxframe}{HTML}{D96C76}
\definecolor{taskboxtitle}{HTML}{E47C85}
\definecolor{taskboxbody}{HTML}{FFF7F7}

\newtcolorbox{taskexample}[1]{
  enhanced,
  breakable,
  width=\columnwidth,
  colback=taskboxbody,
  colframe=taskboxframe,
  colbacktitle=taskboxtitle,
  coltitle=white,
  fonttitle=\small\bfseries,
  fontupper=\small,
  title={#1},
  halign title=center,
  boxrule=0.7pt,
  arc=1.5mm,
  left=2.5mm,
  right=2.5mm,
  top=2mm,
  bottom=2mm,
  before skip=6pt,
  after skip=6pt
}

\newtcolorbox{evaluationcase}[2][]{
  enhanced,
  width=\columnwidth,
  colback=black!1,
  colframe=black!45,
  colbacktitle=black!8,
  coltitle=black,
  fonttitle=\small\bfseries,
  fontupper=\footnotesize,
  title={#2},
  boxrule=0.5pt,
  arc=0.8mm,
  left=2mm,
  right=2mm,
  top=1.5mm,
  bottom=1.5mm,
  before skip=5pt,
  after skip=5pt,
  #1
}

\newtcblisting{promptbox}[1]{
  enhanced,
  breakable,
  listing only,
  width=\columnwidth,
  colback=taskboxbody,
  colframe=taskboxframe,
  colbacktitle=taskboxtitle,
  coltitle=white,
  fonttitle=\small\bfseries,
  title={#1},
  halign title=center,
  boxrule=0.7pt,
  arc=1.5mm,
  left=2.5mm,
  right=2.5mm,
  top=2mm,
  bottom=2mm,
  before skip=6pt,
  after skip=6pt,
  listing options={
    basicstyle=\footnotesize\ttfamily,
    breaklines=true,
    breakautoindent=false,
    breakindent=0pt,
    columns=fullflexible,
    keepspaces=true,
    showstringspaces=false,
    frame=none
  }
}

\title{GeoCodeBench: A Real-World Benchmark for Geospatial Code Generation}
\author{
    Hao Zhou\textsuperscript{\rm 1},
    Quanjun Zhang\textsuperscript{\rm 1}\corresponding,
    Jingzhou Chen\textsuperscript{\rm 1},
    Weifeng Sun\textsuperscript{\rm 2},
    Liang Xiao\textsuperscript{\rm 1}\corresponding
}
\affiliations{
    \textsuperscript{\rm 1}Nanjing University of Science and Technology\\
    \textsuperscript{\rm 2}Singapore Management University\\
    \{125106010779, quanjunzhang, jzchen\}@njust.edu.cn, wfsun@smu.edu.sg, xiaoliang@mail.njust.edu.cn
}

\begin{document}

\maketitle

\begin{abstract}
Large language models (LLMs) have made substantial progress in general code generation, yet their code-generation capabilities in scientific domains, particularly on real-world geospatial tasks, remain insufficiently evaluated. To address this gap, we introduce GeoCodeBench, a real-world benchmark for geospatial code generation. It comprises 178 end-to-end tasks reconstructed from real open-source projects and covers four core categories of geospatial applications. Each task provides a natural-language specification, real geospatial input data, and a reproducible Docker environment, together with a dedicated evaluator for validating the results. Models must generate code that completes the full processing workflow and produces the required geospatial data products. We evaluate 11 state-of-the-art LLMs and two agent frameworks. Even the best-performing model--agent configuration achieves a correctness pass rate below 58\%, revealing clear limitations of current code-generation systems on real-world geospatial tasks. GeoCodeBench provides a reproducible testbed for identifying these capability boundaries, and we hope it will advance the development of LLMs and agents for scientific code generation, particularly in the geospatial domain.
\end{abstract}

\begin{links}
    \link{Code}{https://github.com/zhouhao1024/GeoCodeBench}
\end{links}

\section{Introduction}

Large language models (LLMs) have demonstrated significant capabilities in code generation. Early studies primarily focused on function-level code generation and used test-case execution as the principal criterion for evaluating the functional correctness of generated code \cite{chen2021humaneval,austin2021mbpp,hendrycks2021apps}. As the scope of research expanded from isolated code snippets to complex software tasks, coding agents began to perform software engineering activities such as code comprehension, fault localization, and repair in real-world repositories \cite{yang2024sweagent,wang2025openhands,zhang2026sgagent,hu2026multifixer}. Accordingly, evaluation has also progressed from function-level tasks to repository-level software engineering settings \cite{liu2024repobench,jimenez2024swebench}. However, these benchmarks primarily target general programming and software engineering settings. Their coverage of code generation tasks that depend on specialized knowledge and domain data remains limited.

In recent years, scientific code-generation benchmarks have begun to emerge, partially addressing the limited coverage of specialized domains by general-purpose code-generation benchmarks. The tasks in these benchmarks assess not only a model's ability to implement code but also its capacity to apply domain knowledge, accurately understand the semantics of domain-specific data, and translate this understanding into executable scientific computations. Existing evaluations now span data science \cite{lai2023ds1000,ouyang2026dscodebench}, bioinformatics \cite{tang2023biocoder}, and natural science disciplines, including chemistry \cite{tian2024scicode}.

Geospatial code generation is a representative and challenging setting within scientific code generation. Models must process heterogeneous data using specialized toolchains and within complex dependency environments, correctly apply geospatial domain knowledge, and produce semantically correct data products across realistic end-to-end application settings. Although broader scientific code benchmarks include geoscience tasks, these tasks constitute only a small subset and cannot adequately cover the breadth and diversity of real-world geospatial applications \cite{chen2025scienceagentbench}. Additionally, some automated evaluations of geospatial code generation use individual API calls from specific platforms, such as Google Earth Engine \cite{wu2025autogeeval,wu2025autogeevalplus}, as their basic evaluation units. Such evaluations remain insufficient for systematically characterizing the execution process and the quality of end-to-end geospatial task completion in real-world projects.

To address this gap, we introduce GeoCodeBench, a real-world benchmark for geospatial code generation. Starting from 135,078 Python files mined from open-source repositories, our screening and reconstruction pipeline ultimately produces 178 executable end-to-end tasks. Each task is equipped with a natural-language specification, real input data, a reproducible Docker environment, and a task-specific evaluator. These evaluators enable automated assessment of the correctness of final data products without constraining internal implementations. All tasks undergo human expert review and preliminary validation with strong agents to ensure task executability and evaluation reliability. GeoCodeBench enables the systematic evaluation of LLMs under both direct-generation and iterative agent-based settings.

We evaluate 11 mainstream LLMs and two agent frameworks on GeoCodeBench under a unified evaluation protocol. Experimental results show that current code-generation systems still struggle to reliably complete real-world geospatial tasks.
Our main contributions are as follows:
\begin{itemize}
    \item We introduce GeoCodeBench, a real-world benchmark for geospatial code generation. It comprises 178 end-to-end executable tasks reconstructed from open-source projects and covers four core categories of geospatial applications.
    \item We design an automated evaluation framework that assesses solutions at three levels: program execution, the structure of output products, and result correctness.
    \item We systematically evaluate state-of-the-art large language models and coding-agent frameworks, revealing the limits of their capabilities on real-world geospatial tasks.
\end{itemize}

\section{Related Work}

\subsection{Large Language Models for Code Generation}

Large language models can generate code from natural-language specifications \cite{zhang2026llm4se,jiang2026llmcode}, with Codex demonstrating their effectiveness on function-level tasks \cite{chen2021humaneval}. Code-specialized pretraining and instruction tuning subsequently led to models such as StarCoder, Code Llama, and DeepSeek-Coder, improving multilingual code generation, code infilling, and instruction following \cite{nijkamp2023codegen,wang2023codet5plus,li2023starcoder,roziere2023codellama,guo2024deepseekcoder}. Coding agents further extend one-shot generation by combining LLMs with repository navigation, file editing, execution, and iterative feedback. CodeAct, SWE-agent, and OpenHands can plan, implement, test, and revise solutions over multiple steps \cite{wang2024codeact,yang2024sweagent,wang2025openhands}. These advances expand code generation from isolated snippets to executable software tasks.

\subsection{Code Generation Benchmarks}

Early code-generation benchmarks, such as HumanEval, MBPP, and APPS, focused on function-level synthesis and competition-style programming, with execution-based tests measuring functional correctness \cite{chen2021humaneval,austin2021mbpp,hendrycks2021apps}. Benchmarks such as EvalPlus, LiveCodeBench, and BigCodeBench increased task complexity and realism by strengthening test coverage, mitigating data contamination, and introducing diverse library use and compositional API calls \cite{liu2023evalplus,jain2025livecodebench,zhuo2025bigcodebench}. Building on these advances, code-generation evaluation expanded beyond self-contained problems to repository-level settings \cite{yu2024codereval,jain2024r2e}. RepoBench evaluates repository-level retrieval and code completion using cross-file context, whereas SWE-bench requires models to resolve real-world software issues by modifying repositories and passing associated tests \cite{liu2024repobench,jimenez2024swebench}. More recent benchmarks, including NL2Repo-Bench, ProgramBench, and RepoZero, target long-horizon generation and reconstruction, requiring models or agents to build complete repositories or recover program behavior from sparse specifications \cite{ding2026nl2repo,yang2026programbench,zhang2026repozero}.

\subsection{Code Generation for Scientific Tasks}

Beyond increasing task scale, another line of work specializes code-generation evaluation for scientific domains. DS-1000 and DSCodeBench assess data-science programming with realistic library use \cite{lai2023ds1000,ouyang2026dscodebench}. BioCoder and SciCode focus on bioinformatics and scientific problems in research settings, respectively \cite{tang2023biocoder,tian2024scicode}. ScienceAgentBench targets data-driven scientific discovery and evaluates code generation for individual tasks \cite{chen2025scienceagentbench}. Geospatial code-generation benchmarks have also emerged, covering Python geospatial programming, Google Earth Engine evaluation, and spatial-analysis workflow generation, among other tasks \cite{gramacki2024geospatial,hou2024geocode,wu2025autogeeval,wu2025autogeevalplus,zhang2025geoanalystbench}. However, existing geospatial code-generation benchmarks largely use function-level tests or are restricted to specific platforms, with some additionally relying on human or LLM-based evaluation. Consequently, how to conduct automated, output-oriented evaluation of end-to-end geospatial tasks derived from real-world projects remains underexplored.

\section{GeoCodeBench}

\subsection{Task Definition}

GeoCodeBench formulates geospatial code generation as a set of end-to-end executable tasks. Each task is reconstructed from an open-source project while preserving its original geospatial objective and core processing semantics. Given a natural-language task specification and corresponding real-world input data, a model or coding agent generates code in a designated workspace to implement the complete processing workflow. The resulting data products may include raster datasets, vector datasets, tabular statistics, spatial networks, or other structured geospatial artifacts. A task-specific evaluator verifies the structure of these output products and the correctness of the generated results. Consequently, the model's goal is not to complete an isolated function but to carry out the full process from data loading and analytical computation to output generation.

\begin{figure*}[t]
    \centering
    \includegraphics[width=\textwidth]{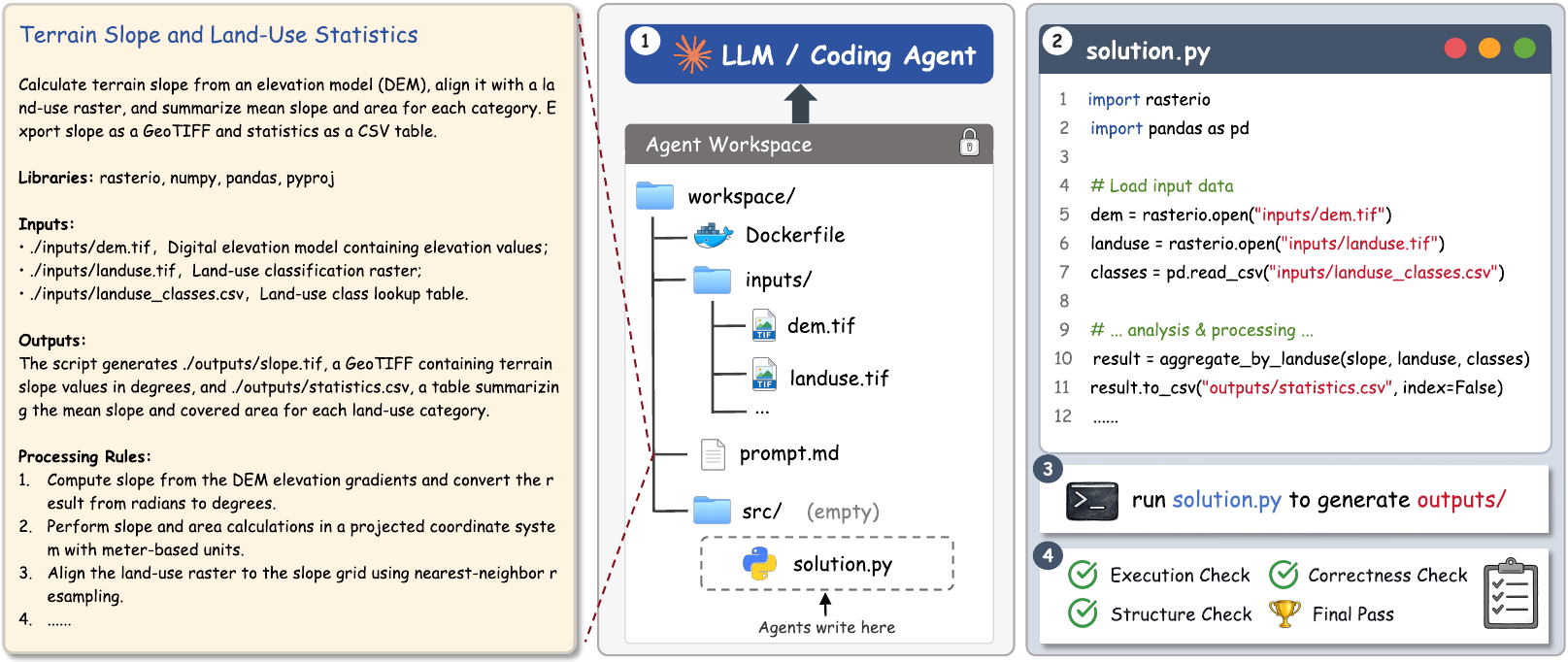}
    \caption{Overview of a GeoCodeBench task instance and its evaluation workflow.}
    \label{fig:task_overview}
\end{figure*}

Figure~\ref{fig:task_overview} presents the standardized workspace provided to models in GeoCodeBench, together with the complete workflow for code generation, execution, and evaluation. For each task, the model or coding agent receives a natural-language specification in \texttt{prompt.md}, real input data under \texttt{inputs/}, a task-specific Docker environment, and an empty \texttt{src/} directory. The specification defines the task objective, available dependencies, inputs, expected outputs, and necessary processing rules without exposing the reference implementation. The reference implementation, reference data products, and task-specific evaluator are maintained on the evaluation side, isolated from the model-facing workspace and inaccessible during code generation. Once the solution has been written, the evaluation runner executes the generated code in the same containerized environment, and the task-specific evaluator compares the resulting data products with the reference results. This design standardizes task interfaces and runtime conditions while preventing the leakage of reference information and evaluation logic.

\subsection{Benchmark Construction}

\begin{figure*}[t]
    \centering
    \includegraphics[width=\textwidth]{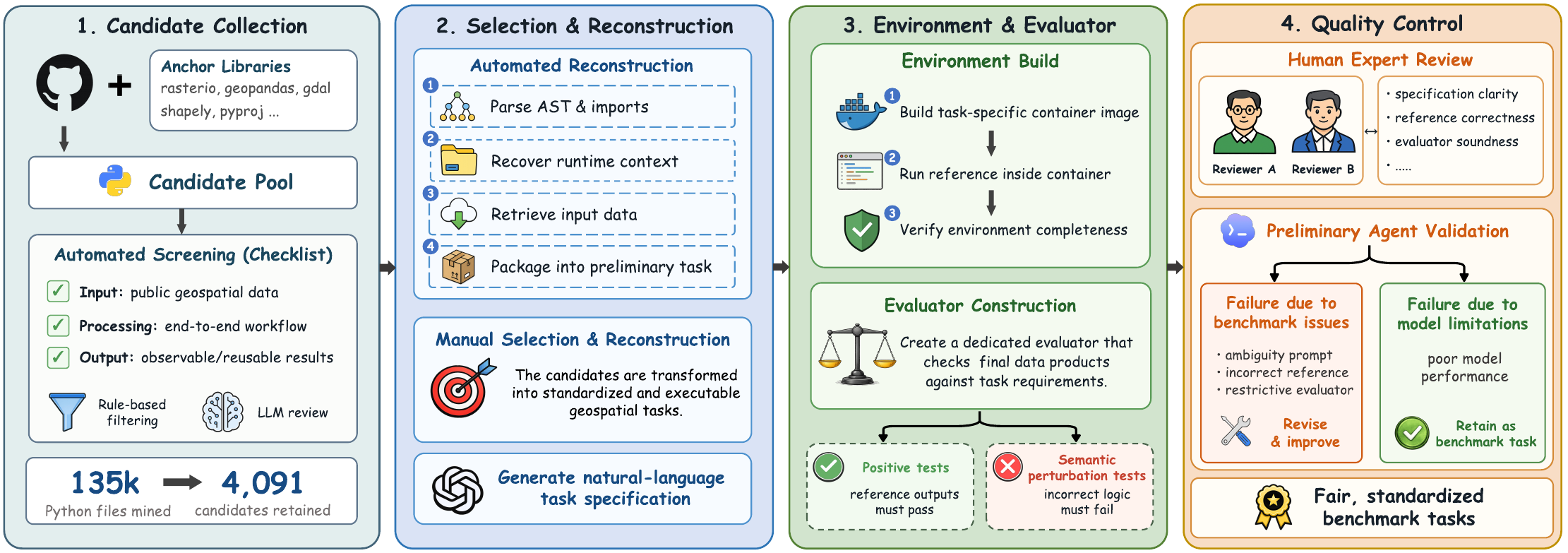}
    \caption{Overview of the GeoCodeBench construction pipeline.}
    \label{fig:construction_pipeline}
\end{figure*}

As illustrated in Figure~\ref{fig:construction_pipeline}, we construct GeoCodeBench through four stages: candidate collection, selection and reconstruction, environment and evaluator design, and quality control. The pipeline transforms source programs from open-source repositories into standardized benchmark instances and preserves their original geospatial objectives and data-processing semantics.

\paragraph{Candidate Collection.}
We construct the initial candidate pool by mining GitHub repositories using geospatial libraries as search anchors. We select nine representative Python libraries spanning raster processing (\texttt{rasterio}, \texttt{rioxarray}, \texttt{xarray}, and \texttt{rasterstats}), vector processing (\texttt{geopandas}, \texttt{shapely}, and \texttt{fiona}), and geospatial tools (\texttt{pyproj} and \texttt{GDAL}). We then collect Python files from real-world projects that explicitly import these libraries, together with metadata from their source repositories. To ensure that the collected programs can be feasibly transformed into task instances, we retain a program only if it satisfies three requirements: (1) \textbf{Input}: it consumes external geospatial data that can be obtained by third parties; (2) \textbf{Processing}: it implements an end-to-end workflow with clear geospatial significance; and (3) \textbf{Output}: it produces observable or reusable computational results.

These requirements are automatically assessed through programmatic rules and LLM-based review. Rule-based matching first removes programs containing hard-coded paths to private local files. An LLM then determines whether each candidate constitutes an end-to-end workflow with clear geospatial significance and assesses the accessibility of its input data (prompts in Appendix~D). For programs that reference local data files through relative paths, repository-tree analysis further verifies that the required inputs are included in the original repository. The screening process requires no item-by-item human verification, enabling code from large-scale GitHub repositories to be processed under consistent criteria and the candidate pool to be continuously expanded. In this stage, we collected 135,078 Python files from GitHub repositories. After automated screening, 4,091 candidate programs proceeded to subsequent task selection and reconstruction.

\paragraph{Selection and Reconstruction.}
Candidates retained after automated screening remain individual source files rather than runnable tasks. We treat each candidate as an execution entry point, parse its import relationships using the abstract syntax tree, recursively collect the repository-local dependencies required for execution, and identify necessary third-party packages. We retrieve input data provided in the original repository. For data that must be obtained externally, we use publicly accessible sources referenced by the source code or project documentation and, where licensing permits, download a fixed snapshot to the task directory. After recovering the runtime context, we organize the candidate program into a self-contained preliminary task; candidates whose runtime context cannot be fully recovered are discarded.

To ensure task quality and diversity, we manually screen the preliminary tasks. Experts assess task completeness, executability, result evaluability, geospatial significance, source-repository quality, and other relevant factors, while also considering diversity in task categories, data types, and tool use. After manual screening, we selected 217 tasks for subsequent standardization. For the selected tasks, we follow the principle of semantic fidelity by removing redundant code and source-specific identifiers unrelated to the target workflow and adjusting repository-specific details such as file paths and program entry points. Throughout this process, we preserve the original geospatial objective, input data, core processing logic, and input--output behavior. This reconstruction also helps mitigate direct memorization from public repositories. We then use an LLM to derive a natural-language task specification from the reference implementation (prompts in Appendix~D).

\paragraph{Environment and Evaluator Design.}
For each task, we construct a Docker image based on its runtime dependencies and execute the reference implementation in the corresponding container to verify environment completeness and generate reference data products. We then manually design a dedicated evaluator based on the task specification and the geospatial semantics embodied in the reference implementation to automatically determine whether a solution passes. The evaluation procedure and decision criteria are detailed in the \emph{Evaluation Framework} subsection. To validate evaluator reliability, we further conduct positive and semantic perturbation tests. Positive tests require the data products generated by the reference implementation to pass all checks. Semantic perturbation tests modify key processing logic in the reference implementation to produce semantically incorrect results and require the evaluator to reject them. After evaluator revision across the final 178 tasks, all reference products pass positive tests, and all 356 semantically perturbed products (two per task) are rejected.

\paragraph{Quality Control.}
To ensure that evaluation results faithfully reflect model capabilities, we subject all standardized tasks to human expert review and preliminary validation with strong coding agents. A total of 178 tasks are retained to form the final GeoCodeBench task set.

\begin{itemize}
    \item \textbf{Human Expert Review.} We invite two experts with experience in Python and geospatial data processing to validate tasks. Each task is independently reviewed by both experts, with attention to the completeness and clarity of the task specification, the correctness of the reference implementation, and the soundness of the evaluator, resolving disagreements through re-examination.
    \item \textbf{Preliminary Agent Validation.} We use strong coding agents to attempt each task using only the materials visible during formal evaluation, and execute and evaluate the generated programs in the same containerized environment. For each failure, experts further determine whether it arises from model limitations or from ambiguity in the task specification, missing environment configuration, incorrect reference results, or an overly restrictive evaluator. When benchmark-side issues are identified, we revise the corresponding components and repeat the validation, while retaining failures attributable to model limitations. This process reduces the risk that benchmark-side issues compromise evaluation fairness. The preliminary results are used solely for benchmark quality control and are excluded from the statistics and comparisons reported in the formal evaluation.
\end{itemize}

\subsection{Evaluation Framework}
\label{sec:evaluation_framework}

\paragraph{Evaluation Procedure.}
After code generation, the evaluation runner executes the program in the task-specific Docker container and directly evaluates the resulting data products rather than relying on unit tests for predefined functions or code similarity. During execution, input data are read-only, and results may be written only to the designated output directory. This design reflects the complexity of geospatial outputs. Geospatial workflows typically produce structured data products rather than simple function return values, and their correctness depends not only on numerical results but also on product structure and spatial semantics. For example, an NDVI GeoTIFF produced by executing the generated code may contain plausible pixel values, yet an incorrect coordinate reference system (CRS) or affine transform can cause spatial misalignment. Although numerically plausible, such a result cannot support reliable spatial overlay or zonal statistics. Therefore, GeoCodeBench uses manually designed and validated task-specific evaluators to automatically assess each solution through the following three stages:
\begin{enumerate}
    \item \textbf{Execution Check.} The generated code must terminate with a successful exit status within the prescribed time and memory limits.
    \item \textbf{Structure Check.} All expected data products must be present and readable in the required formats. The evaluator further validates the structure and metadata required for each product type. For example, a CSV file must contain the required fields, whereas a GeoTIFF must contain the expected bands and preserve the correct coordinate reference system and geotransform.
    \item \textbf{Correctness Check.} The evaluator quantitatively compares the generated data products with the reference results and determines whether they pass according to comparison metrics and tolerance thresholds. These methods include, but are not limited to, MAE or RMSE for continuous values, pixel accuracy or IoU for categorical raster data, precision, recall, and F1 for classification results, and distance or area errors for vector results. Generated results pass when their differences from the reference results fall within the permitted tolerance ranges.
\end{enumerate}
This output-oriented protocol does not prescribe function interfaces or code structures. A solution can pass as long as its data products satisfy the structural and numerical correctness requirements. A task is considered solved only when the solution passes all three stages. Further details are provided in Appendix~A.

\paragraph{Evaluation Metrics.}
We report three cumulative pass rates corresponding to the three evaluation stages: execution pass rate (\textsc{Exec}), structure pass rate (\textsc{Struct}), and correctness pass rate (\textsc{Correct}). Let $N$ denote the total number of tasks, and let $e_i,s_i,c_i\in\{0,1\}$ indicate whether the solution to task $i$ passes the execution, structure, and correctness checks, respectively. We define
\begin{equation}
\mathrm{Exec}=\frac{1}{N}\sum_{i=1}^{N}e_i.
\label{eq:exec}
\end{equation}
\begin{equation}
\mathrm{Struct}=\frac{1}{N}\sum_{i=1}^{N}e_i s_i.
\label{eq:struct}
\end{equation}
\begin{equation}
\mathrm{Correct}=\frac{1}{N}\sum_{i=1}^{N}e_i s_i c_i.
\label{eq:correct}
\end{equation}
\textsc{Exec} measures the proportion of generated solutions that execute successfully. \textsc{Struct} additionally requires the generated data products to pass the structure check, while \textsc{Correct} requires the final result to pass the correctness check and serves as the primary measure of task success. Each task-specific evaluator converts its comparison results into the corresponding binary indicator according to the applicable tolerance thresholds. All three metrics use the total number of tasks in the benchmark as the denominator and are reported as percentages. Because each successive metric incorporates all requirements of the preceding stages, the three rates satisfy $\mathrm{Correct}\leq\mathrm{Struct}\leq\mathrm{Exec}$.

\subsection{Benchmark Statistics}

\begin{figure}[t]
    \centering
    \includegraphics[width=\columnwidth]{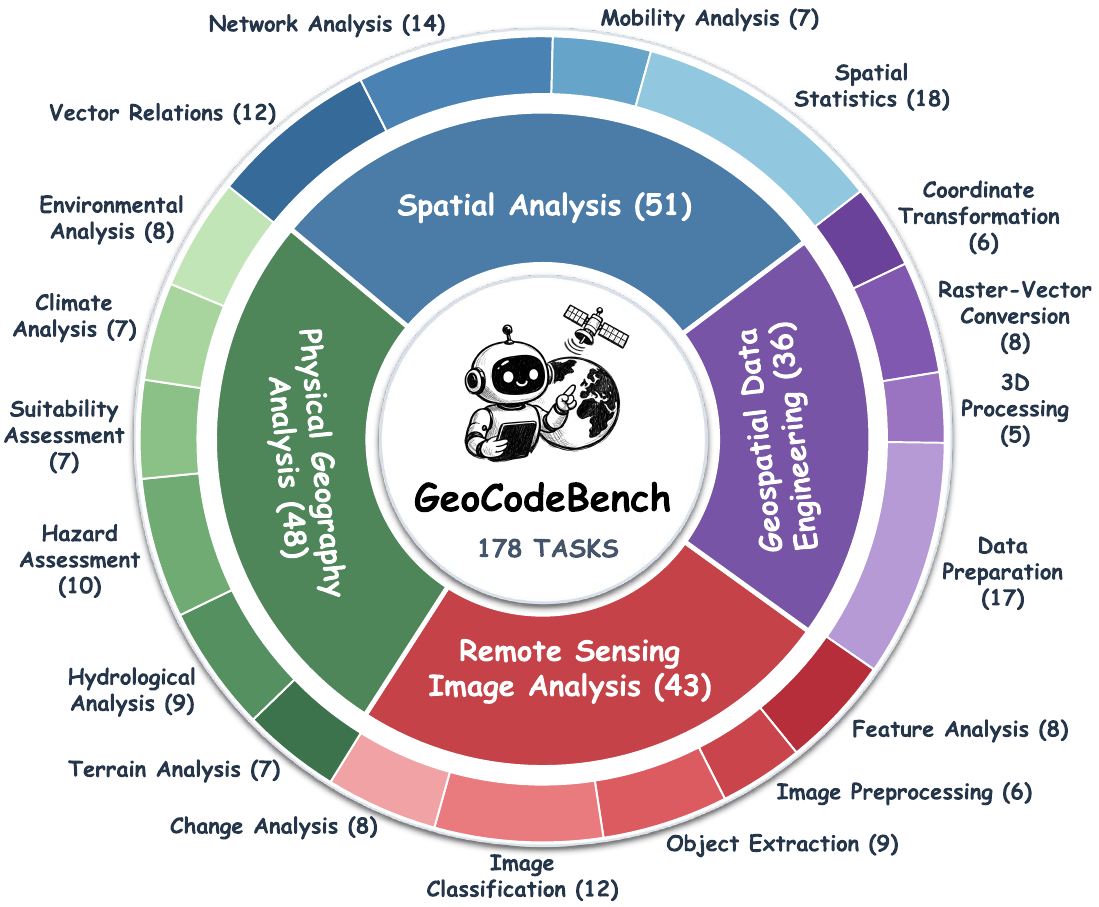}
    \caption{Distribution of GeoCodeBench tasks across four major categories and 19 subcategories.}
    \label{fig:task_taxonomy}
\end{figure}

GeoCodeBench contains 178 end-to-end executable tasks drawn from 162 open-source code repositories. To characterize task coverage, we develop a taxonomy comprising four major categories and 19 subcategories based on the primary geospatial objective of each task. The taxonomy covers spatial analysis, geospatial data engineering, remote-sensing image analysis, and physical-geography analysis. Figure~\ref{fig:task_taxonomy} shows the task distribution across categories, which is well balanced among spatial analysis (51), physical-geography analysis (48), remote-sensing image analysis (43), and geospatial data engineering (36). The final task set involves 25 specialized geospatial packages, reflecting the diversity of the benchmark in task types and tool use.

\begin{table}[t]
    \centering
    {\small
    \begin{tabular}{@{}p{0.68\columnwidth}r@{}}
        \toprule
        \textbf{Statistic} & \textbf{Value} \\
        \midrule
        \multicolumn{2}{@{}l}{\textbf{Scale and coverage}} \\
        Tasks & 178 \\
        Source repositories & 162 \\
        Major categories / subcategories & 4 / 19 \\
        Distinct geospatial packages & 25 \\
        \midrule
        \multicolumn{2}{@{}l}{\textbf{Task complexity}} \\
        Prompt length, mean (tokens) & 673 \\
        Reference code, mean [range] (LOC) & 140 [26--861] \\
        Third-party packages, mean & 4 \\
        \midrule
        \multicolumn{2}{@{}l}{\textbf{Difficulty}} \\
        Easy / medium / hard & 55 / 81 / 42 \\
        \bottomrule
    \end{tabular}}
    \caption{Summary statistics of GeoCodeBench.}
    \label{tab:benchmark_statistics}
\end{table}

Table~\ref{tab:benchmark_statistics} summarizes the scale and task complexity of GeoCodeBench. Task specifications contain an average of 673 tokens, while reference implementations contain an average of 140 lines of code and range from 26 to 861 lines. Two domain experts assign tasks to easy (55), medium (81), and hard (42) levels by assessing workflow complexity, data organization, and required geospatial knowledge, resolving disagreements through discussion and re-examination. See Appendix~C for details and task examples.

\section{Experiments and Results}

\begin{table*}[t]
    \centering
    {\small
    \begin{tabular}{@{}l@{\hspace{10pt}}l@{\hspace{12pt}}c@{\hspace{6pt}}c@{\hspace{6pt}}c@{\hspace{8pt}}c@{\hspace{8pt}}c@{\hspace{8pt}}c@{}}
        \toprule
        \textbf{Agent} & \textbf{Model} & \textsc{Exec} (\%) $\uparrow$ & \textsc{Struct} (\%) $\uparrow$ & \textsc{Correct} (\%) $\uparrow$ & $\Delta$\textsc{Correct} (pp) $\uparrow$ & \textbf{Tokens (M)} $\downarrow$ & \textbf{Total Cost (\$)} $\downarrow$ \\
        \midrule
        \multirow{11}{*}{\textbf{OpenHands}}
        & GLM-5.2          & 97.75 & 88.20 & \textbf{\underline{57.87}} $\pm$ 0.00 & 15.92 & 84.76  & 45.67 \\
        & GLM-5.1          & 96.63 & 83.71 & 51.87 $\pm$ 0.65 & 15.17 & 72.23  & 26.43 \\
        & Kimi-K2.7-Code   & 97.75 & 85.96 & 50.75 $\pm$ 1.17 & 19.10 & 56.90  & 21.39 \\
        & DeepSeek-V4-Pro  & 96.07 & 84.27 & 49.06 $\pm$ 1.30 & \textbf{\underline{25.09}} & 37.88  & 28.27 \\
        & DeepSeek-V4-Flash & 93.82 & 80.90 & 40.82 $\pm$ 2.13 & 18.72 & 59.77  & \textbf{\underline{3.88}}  \\
        & DeepSeek-V3.2    & 95.51 & 74.16 & 37.08 $\pm$ 2.25 & 18.35 & 149.33 & 14.48 \\
        & MiniMax-M2.7     & 91.57 & 69.10 & 28.09 $\pm$ 1.49 & 12.36 & 89.78  & 6.77 \\
        & Qwen3.7-Max      & 96.63 & 82.58 & 46.82 $\pm$ 0.86 & 6.93  & \textbf{\underline{34.74}} & 15.86 \\
        & Qwen3.6-Plus     & 96.07 & 80.34 & 44.19 $\pm$ 2.34 & 16.85 & 86.46  & 21.75 \\
        & Qwen3.6-Flash    & 93.26 & 71.91 & 31.65 $\pm$ 1.72 & 19.48 & 150.41 & 20.53 \\
        & Sonnet-4.6       & 97.75 & 85.39 & 53.93 $\pm$ 0.56 & 17.60 & 41.30  & 47.88 \\
        \midrule
        \multirow{11}{*}{\textbf{Claude Code}}
        & GLM-5.2          & \textbf{\underline{98.88}} & 88.20 & 56.93 $\pm$ 1.41 & 14.98 & 120.27 & 57.67 \\
        & GLM-5.1          & 96.63 & 83.71 & 49.81 $\pm$ 0.86 & 13.11 & 76.23  & 19.51 \\
        & Kimi-K2.7-Code   & \textbf{\underline{98.88}} & \textbf{\underline{89.33}} & 53.56 $\pm$ 1.41 & 21.91 & 123.21 & 29.27 \\
        & DeepSeek-V4-Pro  & \textbf{\underline{98.88}} & 87.08 & 46.25 $\pm$ 0.86 & 22.28 & 78.96  & 36.17 \\
        & DeepSeek-V4-Flash & 94.94 & 78.09 & 41.76 $\pm$ 2.88 & 19.66 & 92.90  & 4.47  \\
        & DeepSeek-V3.2    & 87.08 & 67.98 & 41.39 $\pm$ 2.65 & 22.66 & 384.71 & 36.07 \\
        & MiniMax-M2.7     & 93.26 & 71.35 & 27.15 $\pm$ 1.81 & 11.42 & 127.98 & 19.74 \\
        & Qwen3.7-Max      & 97.19 & 84.27 & 50.94 $\pm$ 0.32 & 11.05 & 98.73  & 21.64 \\
        & Qwen3.6-Plus     & 97.75 & 82.58 & 41.95 $\pm$ 1.97 & 14.61 & 92.12  & 7.83 \\
        & Qwen3.6-Flash    & 91.57 & 67.98 & 28.65 $\pm$ 1.69 & 16.48 & 254.41 & 9.90  \\
        & Sonnet-4.6       & 98.31 & 83.71 & 52.25 $\pm$ 1.69 & 15.92 & 51.26  & 45.19 \\
        \bottomrule
    \end{tabular}}
    \caption{Overall agent-based results on GeoCodeBench. \textsc{Correct} reports the mean and standard deviation across three independent runs, and $\Delta$\textsc{Correct} is the change in mean \textsc{Correct} relative to direct generation with the same model, reported in percentage points (pp).}
    \label{tab:agent_results}
\end{table*}

\subsection{Experimental Setup}

\textbf{Settings.} We evaluate GeoCodeBench under two settings: direct code generation and agent-based code generation. In the direct-generation setting, a model generates a solution in a single response without execution feedback or iterative revision. For all LLMs, we set the temperature to 0.2 and use the default values for all other parameters. We run each model independently three times and report the mean and standard deviation across the three runs. In the agent-based setting, we employ two representative agent frameworks, OpenHands \cite{wang2025openhands} and Claude Code \cite{anthropic2025claudecode}. Both frameworks allow models to inspect the task workspace, execute code, and iteratively refine their solutions based on execution feedback (up to 80 interaction turns per task). To account for agent non-determinism, we run each model--framework configuration independently three times and report the three-run mean and standard deviation for \textsc{Correct}; overall model rankings remain consistent across runs. Additional execution settings are provided in Appendix~B.

\textbf{Models.} We evaluate eleven mainstream LLMs: GLM-5.2 and GLM-5.1 \cite{zai2026glm52,zai2026glm51}, Kimi-K2.7-Code \cite{moonshot2026kimik27code}, DeepSeek-V4-Pro and DeepSeek-V4-Flash \cite{deepseek2026v4}, DeepSeek-V3.2 \cite{deepseek2025v32}, MiniMax-M2.7 \cite{minimax2026m27}, Qwen3.7-Max, Qwen3.6-Plus, and Qwen3.6-Flash \cite{qwen2026qwen37max,qwen2026qwen36plus,qwen2026qwen36flash}, and Sonnet-4.6 \cite{anthropic2026sonnet46}. Each model is evaluated under three configurations, namely direct generation, OpenHands, and Claude Code.

\subsection{Performance of LLMs}

\begin{table}[t]
    \centering
    {\small
    \begin{tabular}{@{}l@{\hspace{6pt}}c@{\hspace{6pt}}c@{\hspace{6pt}}c@{}}
        \toprule
        \textbf{Model} & \textsc{Exec} (\%) $\uparrow$ & \textsc{Struct} (\%) $\uparrow$ & \textsc{Correct} (\%) $\uparrow$ \\
        \midrule
        GLM-5.2          & 74.16 & 63.30 & \textbf{\underline{41.95}} $\pm$ 2.65 \\
        GLM-5.1          & 66.85 & 58.99 & 36.70 $\pm$ 3.43 \\
        Kimi-K2.7-Code   & 64.23 & 53.00 & 31.65 $\pm$ 3.29 \\
        DeepSeek-V4-Pro  & 52.25 & 41.76 & 23.97 $\pm$ 0.86 \\
        DeepSeek-V4-Flash & 45.13 & 36.52 & 22.10 $\pm$ 2.65 \\
        DeepSeek-V3.2    & 44.19 & 33.90 & 18.73 $\pm$ 3.29 \\
        MiniMax-M2.7     & 39.89 & 30.34 & 15.73 $\pm$ 1.12 \\
        Qwen3.7-Max      & 73.78 & \textbf{\underline{64.42}} & 39.89 $\pm$ 2.03 \\
        Qwen3.6-Plus     & 58.99 & 46.63 & 27.34 $\pm$ 2.13 \\
        Qwen3.6-Flash    & 37.45 & 24.16 & 12.17 $\pm$ 1.41 \\
        Sonnet-4.6       & \textbf{\underline{74.53}} & 60.67 & 36.33 $\pm$ 1.62 \\
        \bottomrule
    \end{tabular}}
    \caption{Overall direct-generation results on GeoCodeBench, averaged over three runs. The $\pm$ values denote standard deviations for \textsc{Correct}.}
    \label{tab:direct_results}
\end{table}

Table~\ref{tab:direct_results} reports model performance under direct code generation. GLM-5.2 achieves the highest \textsc{Correct} score of 41.95\% and is the only model to exceed 40\%. This result shows that current LLMs cannot yet reliably complete real-world end-to-end geospatial tasks.

Even at the execution stage, where pass rates are highest, models still face challenges, with the highest \textsc{Exec} score reaching only 74.53\%. This is because, in the direct-generation setting, models must handle heterogeneous geospatial data and orchestrate multiple specialized software libraries for data loading, spatial computation, and output generation without runtime feedback. Errors in data handling or API usage at any stage can therefore cause execution to fail. In addition, for most models, the performance drop from \textsc{Struct} to \textsc{Correct} is substantial, indicating that even successful code execution or the production of structurally compliant data products does not imply correct task completion. Accurately implementing geospatial analysis logic remains a major capability bottleneck.

\subsection{Impact of Agent Frameworks}

\begin{figure}[t]
    \centering
    \includegraphics[width=0.9\columnwidth]{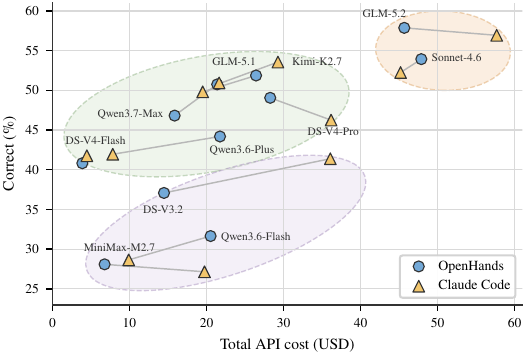}
    \caption{Cost--performance trade-offs of OpenHands and Claude Code across backbone LLMs. Markers connected by a line correspond to the same model.}
    \label{fig:agent_cost_performance}
\end{figure}

Table~\ref{tab:agent_results} summarizes the evaluation results of 11 models under the OpenHands and Claude Code agent frameworks. For every model, all three metrics under both frameworks are higher than the corresponding direct-generation results, with the primary metric, \textsc{Correct}, increasing by 6.93--25.09 percentage points across three-run means. The combination of GLM-5.2 and OpenHands achieves the highest mean \textsc{Correct} score of 57.87\%, closely followed by GLM-5.2 with Claude Code (56.93\%), and overall model rankings remain stable across runs. These consistent improvements across models and frameworks demonstrate that agent frameworks reliably enhance the ability of LLMs to complete end-to-end geospatial tasks.

Across the evaluation stages, agents yield particularly pronounced improvements in code execution and output structure. Most model--agent configurations achieve \textsc{Exec} scores above 96\%. Our analysis of agent trajectories shows that agents execute the generated code and iteratively revise it based on error messages and output results, allowing them to identify problems with explicit feedback, including those involving data handling, API usage, and output structure. This execution-feedback-driven iteration is the primary reason for the substantial improvements in \textsc{Exec} and \textsc{Struct}.

However, the substantial increase in execution pass rates does not yield a commensurate improvement in result correctness, and no model--agent configuration exceeds 58\% on \textsc{Correct}. Agents driven by execution feedback remain limited in identifying and correcting latent logical errors in geospatial tasks. Errors in geospatial algorithm selection, spatial-relation reasoning, scale and unit conversion, NoData handling, or key parameter settings generally do not trigger runtime exceptions and may still produce structurally compliant and numerically plausible data products. Because agents cannot access the reference results or task-specific evaluators, execution feedback alone is insufficient to expose such errors, leaving agents to rely on the geospatial knowledge and reasoning capabilities of their underlying LLMs. This also explains why models that perform well under direct generation tend to retain their relative advantage when paired with agents: iterative interaction can improve the implementation process, but cannot substitute for the domain knowledge and analytical capabilities of the underlying model. Moreover, neither framework dominates overall, with OpenHands and Claude Code achieving nearly identical mean \textsc{Correct} scores across all 11 models (44.74\% vs.\ 44.60\%).

\subsection{Cost--Performance Trade-offs}

\begin{figure}[t]
    \centering
    \includegraphics[width=1\columnwidth]{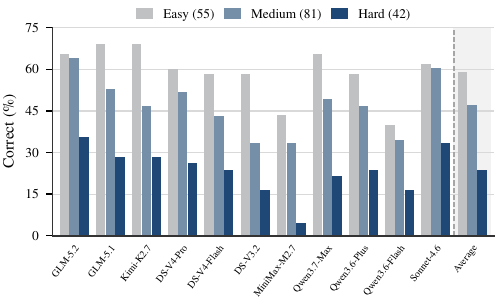}
    \caption{\textsc{Correct} pass rates across difficulty levels under OpenHands. Results are computed over 55 easy, 81 medium, and 42 hard tasks.}
    \label{fig:openhands_difficulty}
\end{figure}

Figure~\ref{fig:agent_cost_performance} compares the API cost and \textsc{Correct} score of OpenHands and Claude Code across different backbone LLMs. The results reveal three relatively distinct regions: GLM-5.2 and Sonnet-4.6 occupy the high-correctness, high-cost region; most models cluster in the medium-correctness, low-to-moderate-cost region; and DeepSeek-V3.2, MiniMax-M2.7, and Qwen3.6-Flash lie in the lower-correctness region. Table~\ref{tab:agent_results} shows that neither higher token consumption nor higher API cost consistently yields higher \textsc{Correct} scores. Actual cost is influenced by multiple factors, including model pricing, caching mechanisms, and interaction turns, while the capability of the backbone model is a more critical determinant of overall performance. Our analysis of the API logs shows that the higher token consumption and aggregate cost of Claude Code primarily stem from its larger initial context. Although explicit caching reduces the cost of repeatedly processing the fixed context, it does not fully offset the overhead accumulated over multiple interaction turns. Detailed interaction-turn and token-usage statistics are provided in Appendix~E.

\subsection{Performance Across Difficulty Levels}

Figure~\ref{fig:openhands_difficulty} compares the \textsc{Correct} scores of individual models across difficulty levels under OpenHands. Models perform relatively well on easy tasks, with the highest score reaching 69.1\%, but performance declines for every model as task difficulty increases. On hard tasks, no model exceeds 35.8\%, and GLM-5.2 achieves the highest score. MiniMax-M2.7 exhibits the sharpest decline, falling from 43.64\% on easy tasks to 4.76\% on hard tasks. As geospatial tasks become more complex, agents must coordinate longer processing workflows and make more accurate domain-specific judgments, yet current systems still perform poorly in both respects.

\subsection{Failure Analysis}

\begin{figure}[t]
    \centering
    \includegraphics[width=\columnwidth]{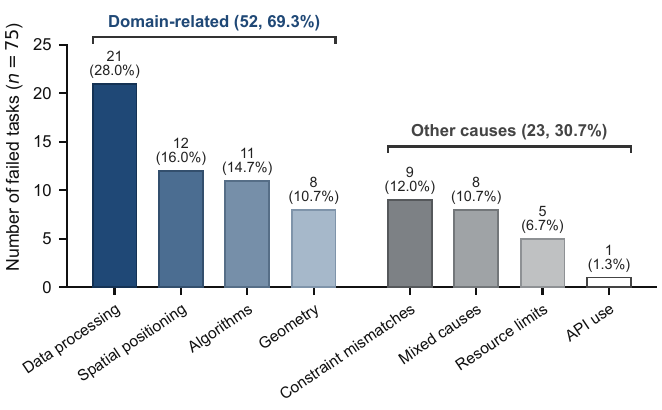}
    \caption{Failure breakdown across all 75 unsuccessful tasks for OpenHands with GLM-5.2.}
    \label{fig:failure_analysis}
\end{figure}

To understand why agents still fail despite high execution rates, we manually audit all 75 failed trajectories of OpenHands with GLM-5.2 (Figure~\ref{fig:failure_analysis}). Domain-related processing errors dominate, accounting for 52 failures (69.3\%), primarily in data processing (21) and spatial positioning (12), while four of the eight mixed-cause failures also involve domain issues (56 failures, or 74.7\%, in total). By contrast, constraint mismatches (9), resource limits (5), and API-use errors (1) account for far fewer failures. This distribution indicates that iterative execution feedback already resolves most syntactic and library issues, leaving geospatial domain reasoning and spatial semantics as the primary bottleneck.

\section{Conclusion}

We introduce GeoCodeBench, a benchmark for geospatial code generation comprising 178 real-world end-to-end tasks. We conduct a comprehensive evaluation of 11 mainstream LLMs and two agent frameworks. The results show that, although agents improve task performance, they remain insufficient to address key challenges in domain reasoning and end-to-end task completion. GeoCodeBench provides a foundation for further investigating these challenges and developing more reliable geospatial code-generation systems.

\section*{Acknowledgments}
This work was supported by the National Natural Science Foundation of China under Grants 62471235 and 62501283, the Frontier Technologies Research and Development Program of Jiangsu Province under Grant BF2024070, and the Natural Science Foundation of Jiangsu Province under Grant BK20251458.

\bibliography{references}

\clearpage
\appendix
\setcounter{secnumdepth}{2}
\setcounter{figure}{0}
\setcounter{table}{0}
\renewcommand{\thefigure}{A\arabic{figure}}
\renewcommand{\thetable}{A\arabic{table}}
\raggedbottom

\section{Evaluation Details}
\label{app:evaluation}

This appendix expands the evaluation procedure described in the main
paper. It documents the design and validation of the task-specific
evaluators and provides representative examples of how generated data
products are assessed.

\subsection{Evaluator Design and Decision Criteria}
\label{app:evaluator-design}
\label{app:metrics}

Each task is paired with a dedicated, manually designed evaluator. The
evaluator is maintained on the benchmark side and remains inaccessible
during code generation. Based on the task specification, reference
implementation, and geospatial semantics of the expected outputs,
domain experts first determine which properties need to be validated
for each task. These properties may include output structure, numerical
values, spatial patterns, geometries, attributes, and consistency across
multiple output products. Each evaluator therefore applies a customized
set of checks for the corresponding task and its expected outputs.
Table~\ref{tab:evaluator-checks} summarizes representative check
dimensions for different output-product types.

After determining what needs to be evaluated, domain experts manually
establish the corresponding comparison metrics and tolerance thresholds
based on the task semantics and their experience in geospatial data
processing. Deterministic properties generally require exact agreement,
whereas numerical tolerances accommodate floating-point variation and
minor differences introduced by geospatial operations. When a single
metric may conceal spatially structured errors, the evaluator combines
multiple complementary criteria. All criteria and thresholds are
validated and finalized before formal model evaluation, and a result
passes only when all required checks are satisfied.

\begin{table*}[t]
\centering
\footnotesize
\setlength{\tabcolsep}{4pt}
\renewcommand{\arraystretch}{0.96}
\begin{tabular}{@{}
  >{\raggedright\arraybackslash}p{0.115\textwidth}
  >{\raggedright\arraybackslash}p{0.405\textwidth}
  >{\raggedright\arraybackslash}p{0.435\textwidth}
@{}}
\toprule
\textbf{Output type} & \textbf{Structural checks} &
\textbf{Correctness checks} \\
\midrule
Raster &
\checkitem{File existence and readability}
\checkitem{Band count and dimensions}
\checkitem{CRS and affine transform}
\checkitem{Required data type, NoData policy, and compression}
\checkitem{Pixel ranges, masks, and class labels} &
\checkitem{MAE and RMSE for continuous values}
\checkitem{Spatial correlation and valid-region coverage}
\checkitem{Pixel agreement, IoU, precision, and recall}
\checkitem{Summary statistics and spatial-location agreement} \\
\midrule
Vector &
\checkitem{File or layer readability}
\checkitem{CRS, field schema, and geometry type}
\checkitem{Feature count and unique identifiers}
\checkitem{Nonemptiness, where required, and valid geometries}
\checkitem{Coordinate validity} &
\checkitem{Identifier- or proximity-based matching}
\checkitem{Feature precision and recall}
\checkitem{Geometric IoU for polygonal features}
\checkitem{Hausdorff, centroid, or endpoint distance, as applicable}
\checkitem{Area, length, direction, attributes, and topology} \\
\midrule
Tabular and structured records &
\checkitem{CSV, XLSX, JSON, or text parsability}
\checkitem{Columns, order, and nested fields}
\checkitem{Data types, row counts, and keys}
\checkitem{Ordering and uniqueness}
\checkitem{Required handling of missing and non-finite values} &
\checkitem{Key- or row-based alignment and coverage}
\checkitem{Exact matching or F1 for categorical or set-valued fields}
\checkitem{MAE, maximum or relative error, and correlation}
\checkitem{Ordering, aggregation, and cross-field consistency} \\
\midrule
Visualization image &
\checkitem{PNG, JPEG, or SVG readability}
\checkitem{Dimensions, color mode, and resolution}
\checkitem{Pixel variance and color diversity to reject blank images}
\checkitem{Required layouts, layers, markers, titles, and other
task-specific visual elements} &
\checkitem{Generally not evaluated independently; semantic correctness
is assessed through associated numerical or geospatial outputs} \\
\midrule
Multi-dimensional scientific data &
\checkitem{NetCDF, NPY, or NPZ loadability}
\checkitem{Array shape and available dimension names}
\checkitem{Applicable variables, data types, and coordinates}
\checkitem{Available attributes and metadata} &
\checkitem{Element-wise MAE, RMSE, or agreement}
\checkitem{Correlation and variable statistics}
\checkitem{Valid masks}
\checkitem{Coordinate-axis and metadata consistency} \\
\midrule
Spatial network &
\checkitem{Record parsability and required nonemptiness}
\checkitem{Node and edge attributes}
\checkitem{Coordinates, weights, costs, and distances}
\checkitem{Valid path geometries}
\checkitem{Task-specific constraints on duplicate edges and self-loops} &
\checkitem{Node and edge coverage}
\checkitem{Required connected-component and degree structure}
\checkitem{Required or equivalently matched start and end nodes}
\checkitem{Path continuity and geometric connections}
\checkitem{Route length, cost, time, and constraint satisfaction}
\checkitem{Relative error, endpoint distance, or Hausdorff distance} \\
\bottomrule
\end{tabular}
\caption{Representative evaluator checks for structural and semantic
correctness across output-product types.}
\label{tab:evaluator-checks}
\end{table*}

\vspace{-1pt}
\subsection{Evaluator Validation}
\label{app:evaluator-validation}

We validate the reliability of the task-specific evaluators through
three complementary stages: reference-product positive tests, semantic
perturbation tests, and a preliminary audit using a strong agent. The
first two stages respectively examine whether the evaluators accept
known-correct reference products and reject products containing
task-critical semantic errors. The third uses a strong agent to generate
candidate solutions with different implementation approaches, further
examining whether the manually specified metrics and tolerance
thresholds are overly strict. All checks, decision
criteria, and tolerance thresholds are finalized before formal model
evaluation, and outputs from the formal experiments are not used to
adjust the evaluators.

\paragraph{Reference-Product Positive Tests.}
We run the complete evaluation pipeline on all 178 reference products,
requiring each to pass every applicable structure and correctness check.
Of these, 157 pass without evaluator modification, while the remaining
21 reveal issues requiring adjustments to evaluator checks or tolerance
settings. We revise affected evaluators and repeat the tests before
formal evaluation. Afterward, all 178 reference products pass their
evaluators. This verifies consistency among the task specification,
reference implementation, reference products, and evaluator.

\paragraph{Semantic Perturbation Tests.}
Positive tests alone cannot demonstrate whether an evaluator rejects
plausible but semantically incorrect products. We therefore construct
two semantic perturbations per task by modifying critical processing
logic in the reference implementation, yielding 356 perturbed products.
The perturbations cover errors in coordinate handling, band selection,
raster alignment, NoData processing, unit conversion, spatial
relationships, algorithm selection, and key parameters. Where possible,
the perturbed products remain readable and structurally compliant so
that they are assessed primarily by the correctness checks. After
evaluator revision, all 356 perturbed products are rejected,
demonstrating that the evaluators can distinguish the constructed error
types and avoid accepting semantically incorrect products because of
missing checks or overly permissive decision criteria.

\paragraph{Preliminary Agent-Based Audit.}
Because the comparison metrics and tolerance thresholds are manually
specified by domain experts, they may initially be overly strict and
reject otherwise valid solutions. Before formal evaluation, we
use Codex with GPT-5.6 to generate multiple independent candidate solutions
for each task. Stochastic LLM generation and agent trajectories produce
diverse candidate solutions across independent runs. These solutions
differ in code organization, API choices, and implementation details,
thereby covering multiple plausible implementation approaches.

For each solution rejected by the evaluator, domain experts
assess whether the rejection reflects a solution error or an overly
restrictive evaluator. The experts distinguish model-side
errors, such as misunderstanding task semantics, incorrect API use,
or improper data handling, from benchmark-side issues, such as an
ambiguous specification, incomplete environment, incorrect reference
result, or an overly restrictive evaluator criterion or tolerance. When
a benchmark-side issue is identified, we revise the
component and repeat the tests; failures attributable to the
model are retained. Because these outputs are used to
identify and revise benchmark-side issues, the evaluators may
be fitted to these outputs to some extent. Therefore, they
are used solely for benchmark quality control and are excluded
from the formal results. This audit helps
identify and mitigate observable evaluator issues but does not
guarantee coverage of every possible valid implementation.

\paragraph{Tolerance Sensitivity.}
To examine whether our comparative conclusions depend on the exact
numerical tolerance settings, we re-evaluate the outputs under stricter
($0.5\times$) and looser ($2\times$) versions of the original
tolerances. Under both scaled settings, the overall model rankings
remain unchanged, indicating that the reported comparisons are not
sensitive to moderate variations in tolerance thresholds.

\subsection{Representative Evaluation Cases}
\label{app:evaluation-example}

To illustrate how the evaluation pipeline distinguishes outcomes, we
present three cases: an execution failure, a correctness failure after
successful execution and structure validation, and a complete pass.

\noindent\begin{minipage}[t]{\columnwidth}
\begin{evaluationcase}[colback=red!4,colframe=red!75!black,
colbacktitle=red!75!black,coltitle=white,before skip=0pt,
after skip=0pt,top=1.3mm,bottom=1.3mm]{Case 1: Execution Failure}
\textbf{Task ID:}\\[-1pt]
{\scriptsize\ttfamily 30a89cdb5b479961bb606e0a9ba6955a91774cae}\\
\textbf{Difficulty:} hard.\\
\textbf{Outcome:} \textsc{Exec} failed; \textsc{Struct} and
\textsc{Correct} were not evaluated.

\checkitem{\textbf{[Fail]} The process exited with status code 1.}
\checkitem{\textbf{[Fail]} \texttt{AttributeError: numpy.timedelta64
object has no attribute total\_seconds}.}
\end{evaluationcase}

\begin{evaluationcase}[colback=yellow!5,colframe=yellow!55!black,
colbacktitle=yellow!50!black,coltitle=white,before skip=0pt,
after skip=0pt,top=1.3mm,bottom=1.3mm]{Case 2: Correctness Failure}
\textbf{Task ID:}\\[-1pt]
{\scriptsize\ttfamily 0205c26c5a3301576e0ebe19488551d4f0f4d9c9}\\
\textbf{Difficulty:} medium.\\
\textbf{Outcome:} \textsc{Exec} and \textsc{Struct} passed;
\textsc{Correct} failed.

\checkitem{\textbf{[Pass]} \texttt{island\_split.geojson} is readable,
nonempty, and contains four features.}
\checkitem{\textbf{[Pass]} The required \texttt{level\_1},
\texttt{street\_ids}, and geometry fields are present; identifiers are
finite, sorted, and unique.}
\checkitem{\textbf{[Pass]} All geometries are nonempty valid polygons.}
\checkitem{\textbf{[Pass]} Island-ID precision and recall are both
$1.00000$, and per-island crossing-ID accuracy is $1.00000$.}
\checkitem{\textbf{[Fail]} Minimum unsplit-island geometry IoU is
$0.44338$, below the required $0.90$.}
\checkitem{\textbf{[Fail]} Total-area relative error is $0.060309$,
above the permitted $0.001$.}
\end{evaluationcase}
\end{minipage}

\begin{evaluationcase}[colback=green!4,colframe=green!65!black,
colbacktitle=green!65!black,coltitle=white,before skip=0pt]
{Case 3: Complete Pass}
\textbf{Task ID:}\\[-1pt]
{\scriptsize\ttfamily 027f939106dae8eddff4384f8ac2541e9e185c18}\\
\textbf{Difficulty:} medium.\\
\textbf{Outcome:} \textsc{Exec}, \textsc{Struct}, and
\textsc{Correct} all passed.

\checkitem{\textbf{[Pass]} \texttt{flow\_acc\_recompiled.tif} is a
single-band \texttt{float32} GeoTIFF with dimensions $884\times590$,
valid CRS and affine metadata, and an explicit NoData policy.}
\checkitem{\textbf{[Pass]} The output grid matches the input DEM and
contains 351,383 finite, nonnegative accumulation values.}
\checkitem{\textbf{[Pass]} The valid-pixel mask matches the reference,
with IoU $=1.0000$.}
\checkitem{\textbf{[Pass]} Flow-accumulation values match with
MAE $=0.000$, RMSE $=0.000$, and P95 error $=0.000$.}
\checkitem{\textbf{[Pass]} The log-scaled distribution has
\texttt{log\_MAE}$=0.0000$ and correlation $r=1.0000$.}
\checkitem{\textbf{[Pass]} Spatial-pattern correlation and
high-accumulation drainage-pattern IoU are both $1.0000$.}
\checkitem{\textbf{[Pass]} Total accumulation and high-accumulation
pixel count both have relative error $0.0000$.}
\end{evaluationcase}

\section{Experimental Settings}
\label{app:experimental-settings}

This appendix provides the detailed configurations used in the
direct-generation and agent-based experiments.

\begin{table*}[!t]
\centering
\small
\setlength{\tabcolsep}{6pt}
\renewcommand{\arraystretch}{1.10}
\begin{tabular}{@{}
  >{\raggedright\arraybackslash}p{0.18\textwidth}
  >{\raggedright\arraybackslash}p{0.375\textwidth}
  >{\raggedright\arraybackslash}p{0.375\textwidth}
@{}}
\toprule
\textbf{Setting} & \textbf{OpenHands} & \textbf{Claude Code} \\
\midrule
\multicolumn{3}{c}{\textit{Framework and capabilities}} \\
\midrule
Framework version &
1.16.0 &
2.1.150 \\
Agent type &
\texttt{CodeActAgent} &
Claude Code CLI \\
Execution architecture &
Container-native \texttt{DockerWorkspace} &
Host controller with Docker-proxied shell execution \\
Available tools &
Terminal, File Editor, Task Tracker, Think, and Finish &
Read, Write, Edit, Glob, Grep, and Bash \\
Permission mode &
\texttt{NeverConfirm} &
\texttt{bypassPermissions} \\
Network access &
Disabled &
Disabled \\
Memory &
Disabled &
Disabled \\
Sub-agents &
Disabled &
Disabled \\
\midrule
\multicolumn{3}{c}{\textit{Limits and context management}} \\
\midrule
Maximum interactions &
80 turns &
80 turns \\
Overall run timeout &
No explicit trajectory-level wall-clock limit &
No explicit trajectory-level wall-clock limit \\
Per-request timeout &
300 s &
600 s \\
Context management &
\texttt{LLMSummarizingCondenser} with \texttt{max\_size=80} conversation
events and \texttt{keep\_first=4}; up to five retries for a failed hard
context reset; no token-based threshold &
Built-in automatic context compaction at the default threshold
(approximately 95\% context utilization); older tool outputs are removed
before conversation summarization; no custom compaction or truncation
parameters \\
Stopping conditions &
Finish action, maximum-turn limit, framework exception, or unrecoverable
error &
Normal completion, maximum-turn limit, budget limit, or framework
exception \\
Maximum API retries &
5 per LLM request &
10 per API request \\
\midrule
\multicolumn{3}{c}{\textit{Run protocol}} \\
\midrule
Independent runs &
Three runs &
Three runs \\
Reasoning configuration &
\texttt{reasoning\_effort=high} and an extended reasoning budget of
200,000; availability depends on the model interface &
Controlled by Claude Code and the connected model \\
\bottomrule
\end{tabular}
\caption{Configuration of OpenHands and Claude Code in the experiments. Each model--framework configuration is executed in three independent runs; main-table \textsc{Correct} reports the three-run mean and standard deviation, whereas fine-grained analyses (failure audit, interaction/token statistics, contamination stratification, and difficulty/category breakdowns) are computed from the representative primary run.}
\label{tab:agent-config}
\end{table*}

\subsection{Direct-Generation Settings}
\label{app:direct-settings}

For direct generation, each model produces a solution in a single
response without execution feedback or iterative revision. Except for
Sonnet-4.6, which is accessed through the Anthropic API, all models are
invoked through APIs compatible with the OpenAI Chat
Completions format. For API timeouts, rate limits, or service errors, a
generation request is retried up to three times. These API-level retries
do not provide the model with program-execution or evaluation feedback
and therefore do not constitute iterative code repair. The Python code
block is extracted from the model response and written to the designated
source directory for execution and evaluation. The temperature is set
to 0.2, and all other model parameters use their default values. Each
model is run independently three times.

\subsection{Agent Runtime Integration}
\label{app:agent-settings}

We evaluate OpenHands and Claude Code using the same task materials and
task-specific Docker environments.

OpenHands uses a Docker Runtime by default, with its action-execution
components running inside an isolated runtime container. We therefore
use the corresponding GeoCodeBench task image as the base image and add
these components to it, allowing OpenHands to retain its native agent
capabilities while using the required task dependencies. By mounting the
task workspace into the resulting container, OpenHands can inspect and
edit files and execute commands directly in the prescribed environment.

Claude Code is officially provided primarily as a CLI or SDK process
that runs on the host and operates on a local working directory through
tools such as Read, Write, and Bash; unlike OpenHands, its official
runtime architecture does not provide a framework-managed Docker
Runtime built from a designated task image. Consequently, under the
default execution model, Bash commands run on the host rather than
inside the task container, preventing consistent use of the
dependencies and environment prescribed by GeoCodeBench. We therefore
adopt a host-controller/container-executor architecture: Claude Code
handles backbone-LLM interaction, agent-state management, and file
editing on the host, while proxy scripts forward shell commands to the
task container through \texttt{docker exec}. The host and container
mount the same task directory to synchronize code and outputs, while
standard output, standard error, and exit status are returned to Claude
Code for diagnosis and iterative revision. This architecture preserves
Claude Code's native agent capabilities while ensuring that all
generated code runs in the prescribed task-specific environment.
Table~\ref{tab:agent-config} summarizes the framework, trajectory, and
evaluation configurations used in our experiments.

\subsection{Execution Environment and Resource Limits}
\label{app:execution-settings}

All experiments are conducted on the same host machine running Ubuntu
22.04.5 LTS (Linux kernel 5.15.0-179-generic) and equipped with 32 CPU
cores, 64 GB of memory, and 400 GB of storage. Geospatial workflows may
require substantial processing, and without resource limits,
inefficient or non-terminating programs may undermine large-scale
evaluation stability and reproducibility. We therefore run each
solution in its task-specific Docker container and
limit it to 4 CPU cores and 6 GB of memory. We execute at most six tasks
concurrently. Because task scale varies, time limits are defined relative
to the reference runtime. Each reference implementation is timed five times
under the container and resource limits used for
formal evaluation. Let $r_i$ denote the
maximum observed runtime for task $i$; its time limit is set to
$T_i=\max(20\text{ s},1.5r_i)$. A solution that exceeds its time or memory
limit, or terminates with a nonzero exit status, fails the execution
check. Across the 11-model direct-generation evaluation, execution timeouts
account for only 8.50\% (70/824) of all \textsc{Exec} failures,
indicating that the $T_i=\max(20\text{ s},1.5r_i)$ limit is not the
primary cause of execution failures.

\begin{table}[!t]
\centering
\small
\setlength{\tabcolsep}{4pt}
\renewcommand{\arraystretch}{1.08}
\begin{tabular}{@{}p{0.56\columnwidth}
  >{\raggedleft\arraybackslash}p{0.38\columnwidth}@{}}
\toprule
\textbf{Repository statistic} & \textbf{Value} \\
\midrule
Source repositories & 162 \\
Maximum tasks per repository & 3 \\
Primary repository language & Python \\
Commit-date range & 2016-02-29--2026-07-27 \\
Post-2024 source commits & 97 (59.9\%) \\
Stars, mean & 24 \\
\bottomrule
\end{tabular}
\caption{Summary statistics of the source repositories.}
\label{tab:repository-statistics}
\end{table}

\section{GeoCodeBench Details}
\label{app:benchmark-details}

This appendix details GeoCodeBench, including
source-repository provenance and contamination risk, the detailed task
taxonomy and distribution, the difficulty-assignment procedure, and a
representative task example.

\subsection{Source Repositories and Contamination Risk}
\label{app:repository-statistics}

GeoCodeBench contains 178 tasks reconstructed from 162 open-source
repositories, with a maximum of three tasks from any repository.
This broad distribution limits the influence of
any single project on the benchmark. Table~\ref{tab:repository-statistics}
summarizes repository-level statistics, including task counts, commit
dates, primary repository language, and repository popularity.
Repository metadata are recorded upon collection because
attributes such as stars may change.

\begin{table}[!t]
\centering
\small
\setlength{\tabcolsep}{3pt}
\renewcommand{\arraystretch}{1.08}
\begin{tabular}{@{}lccc@{}}
\toprule
\textbf{Model} & \textbf{Release} & \textbf{Pre (\%)} & \textbf{Post (\%)} \\
\midrule
DeepSeek-V3.2 & 2025-12-01 & 38.69 (53/137) & 31.71 (13/41) \\
Sonnet-4.6    & 2026-02-17 & 54.79 (80/146) & 53.13 (17/32) \\
MiniMax-M2.7  & 2026-03-18 & 29.03 (45/155) & 34.78 (8/23) \\
\bottomrule
\end{tabular}
\caption{OpenHands \textsc{Correct} pass rates stratified by repository
commit date relative to model release date for the three
earliest-released models. Values in parentheses denote passed tasks over
subset size.}
\label{tab:contamination-stratification}
\end{table}

Because GeoCodeBench tasks are derived from public GitHub repositories,
we cannot completely rule out the possibility that models encountered
related content during pretraining. To reduce data-contamination risk,
all tasks are reconstructed rather than presented in their original
repository form. During reconstruction, we remove unrelated code and
identifiable source information, standardize file paths and execution
interfaces, and reformulate the original program requirements as
natural-language task specifications. These transformations preserve
task semantics while changing its surface form. In addition, task
sources are broadly distributed and mainly comprise
less-visible geospatial application repositories rather than widely
reused general-purpose software projects. External network access is disabled
during agent runs, preventing agents from searching for or directly
accessing the original repositories. These measures reduce the
risk of retrieving and reusing the original code but cannot
completely eliminate potential training-data contamination.

To further assess potential contamination empirically, we conduct two
additional checks. First, we run memorization probes on 50 tasks and
observe no source-specific identifiers or verbatim text fragments from
the original repositories. Second, we stratify OpenHands \textsc{Correct}
pass rates by source-repository commit date relative to model release
date for the three earliest-released models, which provide the largest
post-release task subsets (Table~\ref{tab:contamination-stratification}).
The pre- and post-release pass rates show limited differences across
these three models. However, because the post-release subsets remain
relatively small (23--41 tasks), potential training-data contamination
cannot be completely ruled out.

\subsection{Detailed Task Taxonomy}
\label{app:taxonomy}

\begin{table*}[!t]
\centering
\small
\setlength{\tabcolsep}{4pt}
\renewcommand{\arraystretch}{1.03}
\begin{tabular}{@{}p{0.72cm}p{3.85cm}p{9.35cm}rr@{}}
\toprule
\textbf{ID} & \textbf{Subcategory} & \textbf{Definition} &
\textbf{Tasks} & \textbf{Share} \\
\midrule
\multicolumn{3}{c}{\textit{I. Geospatial Data Engineering}} &
\textit{36} & \textit{20.2\%} \\
\midrule
I.1 & Data Preparation &
Organizing and standardizing geospatial data for subsequent analysis. &
17 & 9.6\% \\
I.2 & Coordinate Transformation &
Transforming data among spatial references and coordinate systems. &
6 & 3.4\% \\
I.3 & Raster--Vector Conversion &
Converting spatial objects between raster and vector representations. &
8 & 4.5\% \\
I.4 & 3D Processing &
Constructing and transforming point clouds and 3D geospatial products. &
5 & 2.8\% \\
\midrule
\multicolumn{3}{c}{\textit{II. Remote Sensing Image Analysis}} &
\textit{43} & \textit{24.2\%} \\
\midrule
II.1 & Feature Analysis &
Deriving continuous features and statistics from imagery. &
8 & 4.5\% \\
II.2 & Image Preprocessing &
Correcting and standardizing imagery for subsequent analysis. &
6 & 3.4\% \\
II.3 & Object Extraction &
Identifying objects and extracting their spatial properties from
imagery. & 9 & 5.1\% \\
II.4 & Image Classification &
Classifying image pixels or objects and delineating semantic regions. &
12 & 6.7\% \\
II.5 & Change Analysis &
Identifying and quantifying changes from multitemporal imagery. &
8 & 4.5\% \\
\midrule
\multicolumn{3}{c}{\textit{III. Physical Geography Analysis}} &
\textit{48} & \textit{27.0\%} \\
\midrule
III.1 & Terrain Analysis &
Deriving and analyzing terrain and landform characteristics. &
7 & 3.9\% \\
III.2 & Hydrological Analysis &
Characterizing surface-water movement and hydrological structures. &
9 & 5.1\% \\
III.3 & Hazard Assessment &
Quantifying natural-hazard exposure and risk. &
10 & 5.6\% \\
III.4 & Suitability Assessment &
Assessing suitability from spatial conditions and constraints. &
7 & 3.9\% \\
III.5 & Climate Analysis &
Characterizing climatic and atmospheric patterns and changes. &
7 & 3.9\% \\
III.6 & Environmental Analysis &
Characterizing ecological and environmental conditions and changes. &
8 & 4.5\% \\
\midrule
\multicolumn{3}{c}{\textit{IV. Spatial Analysis}} &
\textit{51} & \textit{28.7\%} \\
\midrule
IV.1 & Vector Relations &
Computing topological and geometric relations among vector features. &
12 & 6.7\% \\
IV.2 & Network Analysis &
Analyzing connectivity, accessibility, and routing in spatial networks. &
14 & 7.9\% \\
IV.3 & Mobility Analysis &
Analyzing paths, movement states, and traffic behavior from trajectories. &
7 & 3.9\% \\
IV.4 & Spatial Statistics &
Quantifying spatial patterns, regional statistics, and model
performance. & 18 & 10.1\% \\
\midrule
\multicolumn{3}{r}{\textbf{Total}} & \textbf{178} & \textbf{100\%} \\
\bottomrule
\end{tabular}
\caption{Detailed taxonomy and task distribution of GeoCodeBench
across four major categories and 19 subcategories.}
\label{tab:detailed-taxonomy}
\end{table*}

GeoCodeBench organizes its 178 tasks into four major categories and 19
mutually exclusive subcategories based on their primary scientific
objectives and dominant geospatial processing operations. Tasks spanning
multiple areas are assigned according to the scientific or application
question addressed by their final outputs.
Table~\ref{tab:detailed-taxonomy} defines the taxonomy and reports the
number of tasks in each subcategory.

Guided by UCGIS's ``Python for GIS,'' we select nine complementary
geospatial libraries as search anchors during candidate collection.
Across the final benchmark, \texttt{rasterio}, \texttt{geopandas}, and
\texttt{shapely} cover 55.62\%, 39.89\%, and 34.27\% of tasks,
respectively, with 25 specialized geospatial packages involved overall.
Because GeoCodeBench focuses on real-world workflows that permit
different API implementations, we assess tool coverage at the library
level rather than at the level of individual API calls.

\subsection{Difficulty Assignment}
\label{app:difficulty-assignment}

Two domain experts assign task difficulty before formal model evaluation
through a holistic assessment of processing-workflow complexity, data and
input--output organization, and the required geospatial reasoning and
domain knowledge, resolving disagreements through discussion and
re-examination. Workflow complexity reflects the number and
interdependence of processing steps, while data organization captures
input heterogeneity and relationships among outputs. (1) Easy tasks
typically involve a single standard operation or a short linear
workflow, with simple input--output
organization and only basic geospatial knowledge. Examples include
visualizing GeoTIFFs, computing spectral indices, and reprojecting
coordinate reference systems. (2) Medium tasks combine multiple standard processing steps or
tools, with dependencies among intermediate results, and require
geospatial knowledge to coordinate the workflow. Examples include
multistep raster analysis, remote-sensing image classification, and
integrated vector--raster analysis. (3) Hard tasks typically involve tightly coupled multistage
workflows, heterogeneous or multisource data, or specialized
remote-sensing, geospatial, or machine-learning knowledge. Examples
include deep-learning-based remote-sensing processing, SAR/InSAR
analysis, and multisource geospatial data fusion. These examples illustrate typical characteristics rather than
fixed criteria; assignments still consider the overall workflow, data
organization, and domain-reasoning requirements. Tasks spanning multiple
levels are assigned holistically based on the combined dimensions.

Reference-implementation size is used only as auxiliary evidence for
borderline cases rather than as an independent measure of difficulty.
Implementation length may vary with library choice and coding style.
The assignments are finalized before formal evaluation and are not
determined from model performance. This procedure yields 55 easy, 81
medium, and 42 hard tasks.

\subsection{Representative Task Example}
\label{app:task-examples}

To illustrate the GeoCodeBench workflow, we present a representative
medium-difficulty terrain-analysis task involving coordinate
transformation, volcano-peak detection, raster clipping, hillshade
generation, and multi-format outputs. Figures~\ref{fig:volcano-task-input}
and~\ref{fig:volcano-task-output} show the input and generated products,
and Table~\ref{tab:volcano-task-evaluation} summarizes the task metadata
and evaluation criteria. Together, they illustrate the complete process
from task specification through output generation to automated
evaluation.

\clearpage
\onecolumn

\begin{taskexample}{Volcano Peak Detection and Hillshade Generation}
\textbf{Task description.}
Process a digital elevation model (DEM) to identify the highest
elevation within a specified volcanic region and extract a target area
centered on the detected peak. Generate a hillshade raster using the
specified illumination parameters and create a side-by-side
visualization of the clipped DEM and hillshade. All outputs must satisfy
the required pixel-aligned extent, coordinate reference system (CRS),
data type, NoData value, compression, filename, and output path.

\smallskip
\textbf{Environment and execution.}
You may assume that the required third-party libraries
(\texttt{numpy}, \texttt{matplotlib}, and \texttt{rasterio}) are
installed. Your code will be saved as \path{src/solution.py} and
executed from the project root using
\texttt{python src/solution.py}.

\smallskip
\textbf{Input file.}
The script may read only
\path{./inputs/volcano_area_srtm_dem_epsg9377.tif}. This
single-band GeoTIFF contains SRTM elevation data in EPSG:9377, with
elevation values expressed in meters.

\smallskip
\textbf{Required outputs.}

\path{./outputs/volcano_peak_dem_clip_epsg9377.tif}: a
single-band GeoTIFF containing the DEM clipped around the detected
volcanic peak. Its CRS, data type, and NoData value must match the input
DEM, and it must use LZW compression.

\path{./outputs/volcano_peak_hillshade_az315_alt45.tif}: a
single-band GeoTIFF containing the hillshade for the clipped area. It
must use the \texttt{uint8} data type, a NoData value of 0, and LZW
compression. Its raster dimensions, spatial extent, and affine
transform must exactly match those of the clipped DEM.

\path{./outputs/volcano_dem_hillshade_comparison.png}: a PNG
image with a one-row, two-column subplot layout. The left subplot must
display the clipped DEM using the \texttt{terrain} colormap, include a
colorbar labeled \texttt{Elevation (m)}, and report the detected maximum
elevation in its title. The right subplot must display the hillshade
using the \texttt{Greys\_r} colormap, include a colorbar labeled
\texttt{Value (1--255)}, and report the azimuth and altitude in its
title. The figure must be saved at 150 DPI.

\smallskip
\textbf{Processing rules.}
\begin{enumerate}
\item The initial volcano reference location is longitude
$-75.319$ and latitude $4.892$ in EPSG:4326.
\item Define the peak-search region as a $6000\,\mathrm{m} \times
6000\,\mathrm{m}$ area extending $3000\,\mathrm{m}$ in each direction
from the transformed reference location.
\item Select the highest valid-elevation pixel within the search region
as the volcanic peak, excluding NoData and NaN pixels.
\item Preserve the input DEM's original pixel grid and resolution in
the final crop; do not resample. The highest-elevation pixel must be the
central pixel. For each dimension, choose the odd number of pixels whose
physical span is closest to $3000\,\mathrm{m}$; if two candidates are
equally close, use the larger one. The final extent may differ from
$3000\,\mathrm{m} \times 3000\,\mathrm{m}$ by at most one pixel size in
each direction.
\item Use an azimuth of $315.0^\circ$ and an altitude of $45.0^\circ$
for hillshade generation.
\item Compute the elevation gradients with \texttt{np.gradient}, using
the actual vertical and horizontal pixel sizes from the affine
transform as the respective gradient spacings.
\item Store the hillshade as \texttt{uint8} with NoData set to 0. Assign
0 to pixels corresponding to invalid DEM cells; constrain all remaining
values to $[1,255]$, setting values below 1 to 1.
\end{enumerate}
\end{taskexample}

\begin{table}[htbp]
  \centering
  \small
  \setlength{\tabcolsep}{5pt}
  \renewcommand{\arraystretch}{1.12}
  \begin{tabular}{@{}p{0.20\textwidth}p{0.73\textwidth}@{}}
    \toprule
    \multicolumn{2}{c}{\textit{Task Metadata}}\\
    \midrule
    Category &
    Physical Geography Analysis / Terrain Analysis\\
    Difficulty &
    Medium\\
    Input and outputs &
    One single-band DEM; two single-band GeoTIFF rasters and one PNG
    comparison figure\\
    Libraries &
    \texttt{numpy}, \texttt{rasterio}, and \texttt{matplotlib}\\
    Reference implementation &
    256 lines of Python code\\
    \midrule
    \multicolumn{2}{c}{\textit{Evaluator Checks}}\\
    \midrule
    \textsc{Exec} &
    The program terminates successfully within the prescribed time and
    memory limits.\\
    \textsc{Struct} &
    The required files exist and are readable; the evaluator checks the
    raster band count, CRS, grid, affine transform, data type, NoData
    value, and compression, as well as whether the PNG is a nonblank
    150-DPI landscape image.\\
    \textsc{Correct} &
    The DEM must use the expected odd-sized, input-aligned 3 km grid with
    the detected peak at its center. DEM values require
    $\mathrm{MAE}\leq10^{-6}$ and mask $\mathrm{IoU}\geq0.995$.
    Hillshade requires $\mathrm{MAE}\leq2$, maximum error $\leq8$, and
    correlation $r\geq0.98$.\\
    Semantic perturbation &
    A structurally valid hillshade computed with default unit gradient
    spacing is rejected by \textsc{Correct}
    ($\mathrm{MAE}=104.043$, maximum error $=172$, and $r=0.739$).\\
    \bottomrule
  \end{tabular}
  \caption{Task metadata and evaluator checks for the representative
  volcano task.}
  \label{tab:volcano-task-evaluation}
\end{table}

\twocolumn[{%
  \noindent
  \begin{minipage}[t]{0.48\textwidth}
    \vspace{0pt}
    \centering
    \includegraphics[width=0.6\linewidth]{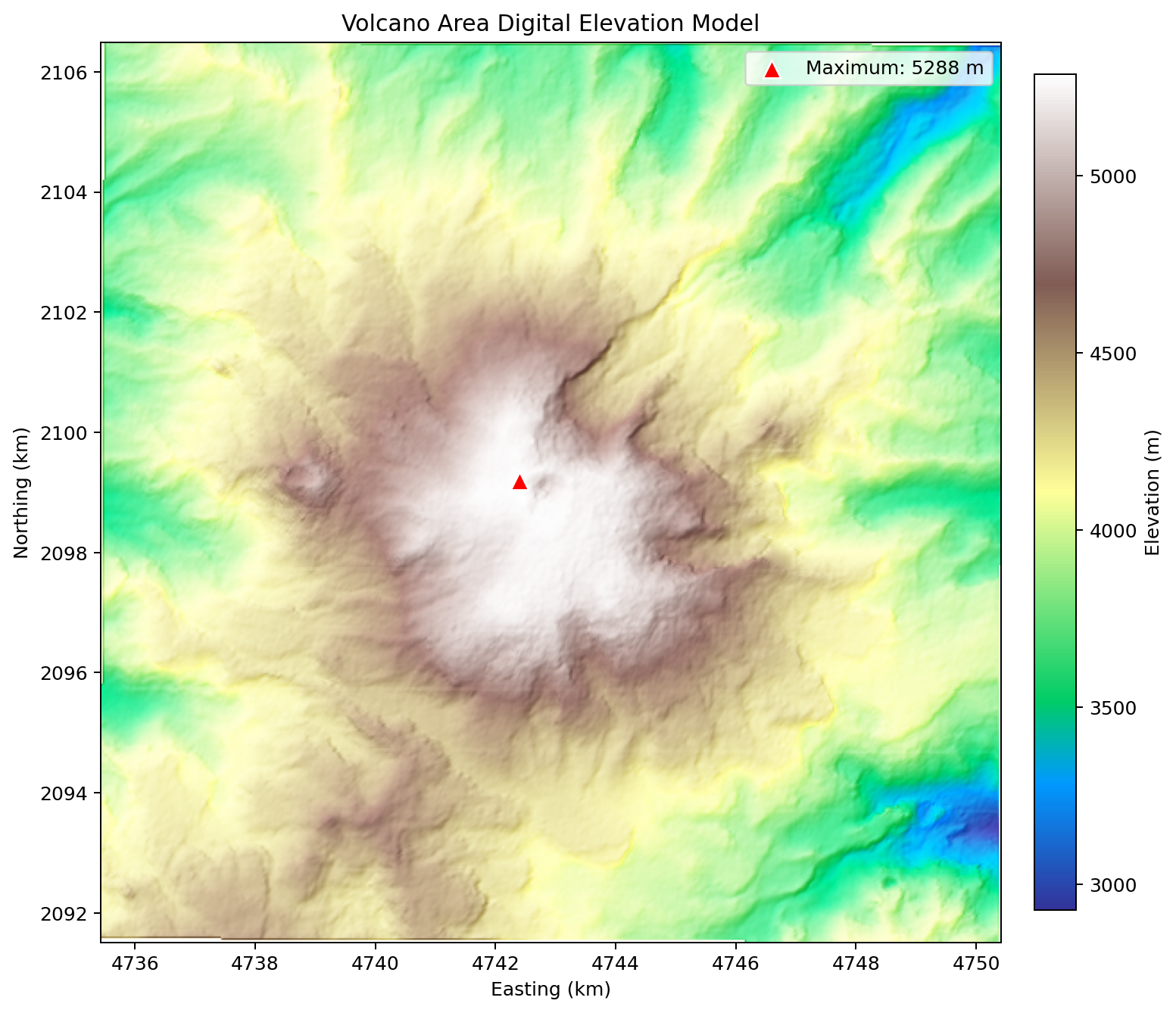}
    \captionof{figure}{Cartographic overview of the input DEM used in the
    representative volcano task. The red marker indicates the detected
    maximum-elevation pixel.}
    \label{fig:volcano-task-input}
  \end{minipage}
  \hfill
  \begin{minipage}[t]{0.48\textwidth}
    \vspace{0pt}
    \centering
    \includegraphics[width=\linewidth]{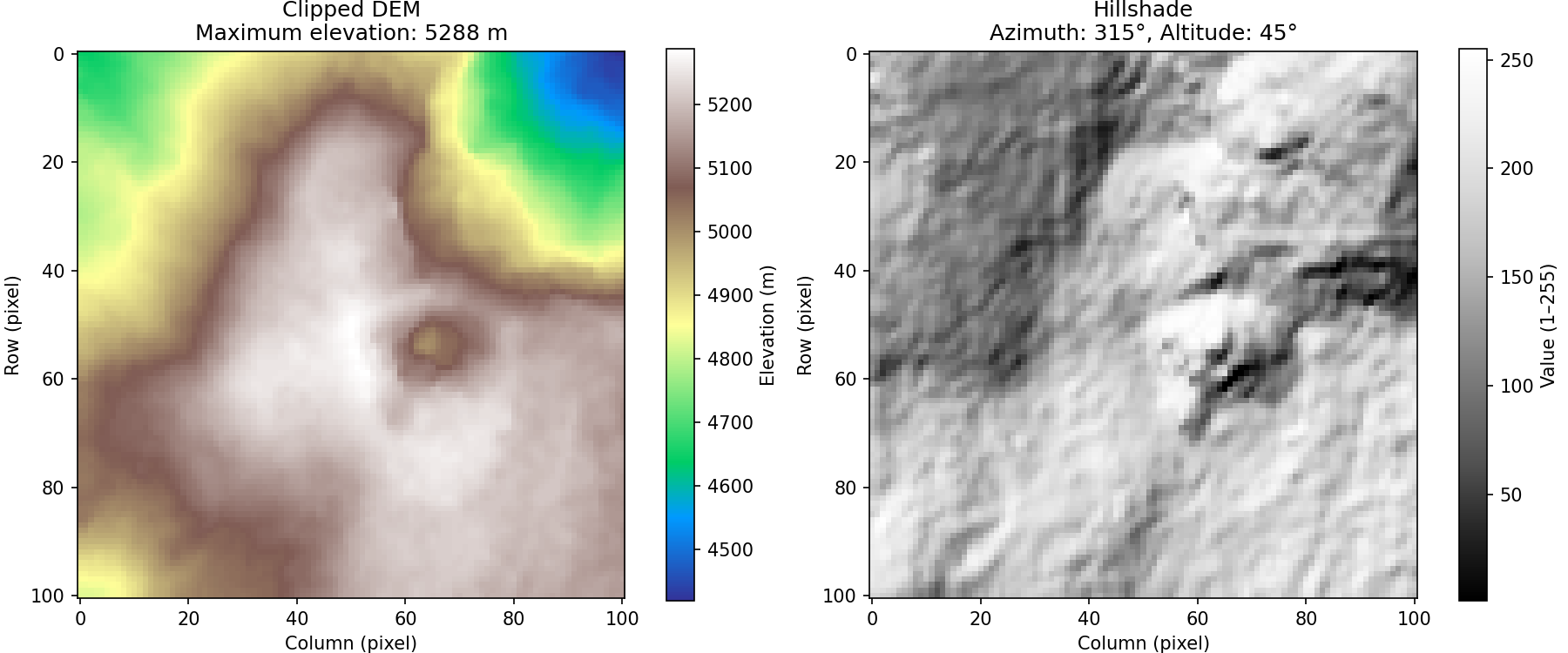}
    \captionof{figure}{Representative output for the volcano peak detection and
    hillshade task. The left panel shows the DEM clipped around the
    detected peak, and the right panel shows the corresponding hillshade
    generated with an azimuth of $315^\circ$ and an altitude of
    $45^\circ$.}
    \label{fig:volcano-task-output}
  \end{minipage}
  \vspace{6pt}
}]

\section{Benchmark-Construction Prompts}
\label{app:prompts}

This appendix provides the prompts used to screen candidate programs
and derive public task specifications during benchmark construction.

\subsection{Candidate-Screening Prompts}
\label{app:screening-prompts}

We use the following system prompt to determine whether a candidate
program implements a complete end-to-end geospatial workflow.

\begin{promptbox}{System Prompt Used for Candidate Screening}
You are an expert code auditor in geospatial computing. Your task is to determine whether the given Python code contains complete end-to-end (E2E) task logic.

Strictly apply the following evaluation criteria. The code must satisfy all six criteria to qualify as a valid E2E task.

1. Input (I): Data Loading
The main execution flow must explicitly load real geospatial data, such as raster or vector files, satellite imagery, digital elevation models, point clouds, or geospatial tables. Data may be loaded from files, network requests, cloud-catalog APIs, or helper functions or classes.

2. Process (P): Core Computation
The code must perform substantial geospatial processing, spatial analysis, or algorithmic computation with clear geoscientific or physical significance. Examples include pixel-level operations such as spectral-index computation, radiometric calibration, or atmospheric correction; spatial operations such as coordinate transformation, resampling, masking, or clipping; and advanced modeling such as land-cover classification or image inference. Simple file transfer, basic format conversion, or metadata printing without substantial data transformation does not satisfy this criterion.

3. Output (O): Result Delivery
After computation, the main execution flow must make at least one result observable or reusable after the script exits. At least one of the following qualifies:

- Persistence: save results to disk, for example through `.to_file`, `.to_csv`, `rasterio.open(..., "w")`, `xarray.Dataset.to_netcdf`, `np.save`, `torch.save`, `plt.savefig`, or `cv2.imwrite`.
- Visualization: render or save figures or maps, for example through `plt.show`, `folium.Map.save`, displayed plots, or an interactive map returned as the final cell output.
- Quantitative reporting: print or log geoscientifically meaningful computed values, such as accuracy, IoU, F1, RMSE, regional statistics, class areas, or change statistics.
- Model artifact export: save trained weights, ONNX files, or inference outputs.

The following do not satisfy the output criterion:

- Printing only execution status, progress, shapes, data types, CRS information, bounds, or other metadata.
- Creating an in-memory result without saving, visualizing, or reporting its computed values.
- Defining functions that return results when those results are never consumed by a persistence, visualization, or reporting action in the main execution flow.
- Writing only logs, configuration files, or empty placeholder files.

4. Domain Restriction
The code must belong specifically to geospatial computing rather than general scientific computing or an unrelated domain.

5. Execution Trigger
The I-P-O pipeline must run when the script is executed from top to bottom. Valid triggers include top-level function calls, class instantiation followed by method invocation, or an `if __name__ == "__main__":` block that drives the workflow. A file containing only function or class definitions does not qualify, even if those definitions could form a complete pipeline.

6. Code-Type Exclusions
The code must be a standalone geospatial processing script. Reject any of the following:

- Test code that uses `pytest`, `unittest`, or `nose`, or is stored in a file named `test_*.py` or `*_test.py`.
- Web-service code that defines routes or handlers using frameworks such as Flask, FastAPI, Django, Tornado, Starlette, or aiohttp.
- Packaging or tooling files, including `setup.py`, `conftest.py`, `__init__.py`, Sphinx `conf.py`, or CLI-only entry points that merely forward command-line arguments to another library without performing geospatial processing in the current process.
- Pure configuration or constants files without executable logic.
\end{promptbox}

\subsection{Task-Specification Generation Prompt}
\label{app:specification-prompt}

We use the following prompt to derive a public task specification from
each reconstructed reference solution. The placeholder
\texttt{\{\{code\_content\}\}} is replaced with the source code of the
reference solution, and the structured output is constrained by the
schema supplied to the model.

\begin{promptbox}{Prompt Used to Generate Task Specifications}
You are designing prompts for a geospatial computing, spatial analysis, and scientific programming code-generation benchmark. I will provide one or more Python source files for a reference solution.

Your objective is to reverse-engineer the code into a concise public task prompt for another LLM. The prompt should test geospatial reasoning and coding ability, not the ability to copy a hidden implementation.

CORE PRINCIPLE:
Expose the task goal, input/output semantics, primary evaluation products, and output-defining constraints.
Do not copy the reference implementation procedure.

Include:
- a clear task description: what the task should accomplish, what the input data represents, and what the outputs should mean;
- exact input file paths;
- exact output file paths;
- output schemas and observable file requirements;
- task-appropriate formulas, thresholds, CRS, NoData policies, random seeds, sorting rules, label definitions, or other output-defining constraints;

Place every requirement in exactly one section:
- `output_contract` is the single source of truth for observable output requirements such as formats, schemas, columns or keys, band count, data type, CRS/alignment, NoData, labels, sorting, and rounding;
- `processing_rules` contains only additional task-definition rules needed to disambiguate the result, such as custom thresholds, spatial or temporal boundary rules, custom formulas, or deterministic seeds;
- never repeat or paraphrase an `output_contract` requirement in `processing_rules`; use an empty `processing_rules` list when the output contract is sufficient.

Do not include:
- step-by-step implementation plans;
- descriptions of how to compute intermediate arrays, how to traverse data, or how the reference implementation applies a parameter;
- standard domain formulas such as NDVI, NDWI, NDBI, slope, hillshade, or Haversine unless the task is explicitly defining a custom/non-standard metric;

Processing rules must be implementation-free, non-overlapping with `output_contract`, and no longer than needed for the task. Include a rule when omitting it would make several reasonable implementations possible and cause unfair evaluation failures. Each item should be a direct custom value, formula, boundary rule, or policy, not a schema requirement or step-by-step explanation.

Good examples:
- "threshold = 0.35"
- "Bengaluru bounds: 77.4 < longitude < 77.8 and 12.8 < latitude < 13.2"
- "custom risk score = 0.6 * flood_index + 0.4 * slope_norm"
- "random seed = 42"

Items such as output columns, output CRS, NoData, sorting, rounding, and class-label descriptions belong only in `output_contract`.

Bad examples:
- "iterate over the raster and assign classes"
- "NDWI = (green - nir) / (green + nir)"

Here is the source code:
{{code_content}}
\end{promptbox}

\section{Additional Experimental Results}
\label{app:additional-results}

This appendix provides expanded experimental results that complement the
aggregate results reported in the main paper. While the main table reports
three-run means and standard deviations for \textsc{Correct}, the
fine-grained interaction, difficulty, and category breakdowns below are
reported from the representative primary run.

\subsection{Agent Interaction and Token Usage}
\label{app:openhands-usage}

\begin{figure*}[!t]
  \centering
  {%
  \small
  \setlength{\tabcolsep}{3.5pt}
  \renewcommand{\arraystretch}{0.90}
  \begin{tabular*}{\textwidth}{@{\extracolsep{\fill}}lrrrrrrr@{}}
    \toprule
    & \multicolumn{3}{c}{\textbf{Interaction turns}} &
    \multicolumn{4}{c}{\textbf{Token consumption}} \\
    \cmidrule(lr){2-4}\cmidrule(lr){5-8}
    \textbf{Model} & \textbf{Total} & \textbf{Mean/task} &
    \textbf{Median} & \textbf{Total (M)} & \textbf{Mean/task (k)} &
    \textbf{Median (k)} & \textbf{P95 (k)} \\
    \midrule
    \multicolumn{8}{c}{\textbf{OpenHands}} \\
    \cmidrule(lr){1-8}
    GLM-5.2            & 3,520          & 19.78          & 16           & 84.76          & 476.2          & 289.4          & 1,401.7 \\
    GLM-5.1            & 3,248          & 18.25          & 14           & 72.23          & 405.8          & 181.0          & 1,650.4 \\
    Kimi-K2.7-Code     & 3,049          & 17.13          & 13           & 56.90          & 319.7          & 166.7          & 1,131.2 \\
    DeepSeek-V4-Pro    & 2,257          & 12.68          & 11           & 37.88          & 212.8          & 143.0          & \textbf{584.6} \\
    DeepSeek-V4-Flash  & 3,098          & 17.40          & 15           & 59.77          & 335.8          & 201.9          & 883.5 \\
    DeepSeek-V3.2      & 6,300          & 35.39          & 34           & 149.33         & 838.9          & 770.8          & 1,588.5 \\
    MiniMax-M2.7       & 3,549          & 19.94          & 17           & 89.78          & 504.4          & 309.3          & 1,385.4 \\
    Qwen3.7-Max        & \textbf{1,975} & \textbf{11.10} & \textbf{9.5} & \textbf{34.74} & \textbf{195.2} & \textbf{126.7} & 612.3 \\
    Qwen3.6-Plus       & 3,502          & 19.67          & 16           & 86.46          & 485.7          & 246.2          & 1,727.7 \\
    Qwen3.6-Flash      & 5,323          & 29.90          & 29           & 150.41         & 845.0          & 602.1          & 2,368.7 \\
    Sonnet-4.6         & 2,078          & 11.67          & 10           & 41.30          & 232.0          & 135.4          & 695.2 \\
    \midrule
    \multicolumn{8}{c}{\textbf{Claude Code}} \\
    \cmidrule(lr){1-8}
    GLM-5.2            & 2,991          & 16.80         & 14         & 120.27         & 675.7          & 471.4          & 2,156.9 \\
    GLM-5.1            & 2,424          & 13.62         & 12         & 76.23          & 428.3          & 265.4          & 1,076.0 \\
    Kimi-K2.7-Code     & 3,575          & 20.08         & 17         & 123.21         & 692.2          & 469.7          & 1,857.6 \\
    DeepSeek-V4-Pro    & 2,524          & 14.18         & 12         & 78.96          & 443.6          & 289.3          & 1,257.4 \\
    DeepSeek-V4-Flash  & 2,860          & 16.07         & 14         & 92.90          & 521.9          & 329.0          & 1,355.0 \\
    DeepSeek-V3.2      & 6,360          & 35.73         & 36         & 384.71         & 2,161.3        & 2,131.6        & 3,851.7 \\
    MiniMax-M2.7       & 3,793          & 21.31         & 17         & 127.98         & 719.0          & 402.6          & 2,691.1 \\
    Qwen3.7-Max        & 3,161          & 17.76         & 15         & 98.73          & 554.7          & 403.2          & 1,335.2 \\
    Qwen3.6-Plus       & 2,970          & 16.69         & 13         & 92.12          & 517.5          & 323.7          & 1,554.5 \\
    Qwen3.6-Flash      & 5,685          & 31.94         & 27         & 254.41         & 1,429.3        & 878.6          & 4,978.4 \\
    Sonnet-4.6         & \textbf{1,694} & \textbf{9.52} & \textbf{8} & \textbf{51.26} & \textbf{288.0} & \textbf{223.8} & \textbf{686.7} \\
    \bottomrule
  \end{tabular*}
  \captionof{table}{Interaction and token usage under OpenHands and Claude Code. Token
  totals are shown in millions (M), and per-task values in thousands (k).}
  \label{tab:agent-usage}
  }
  \vspace{4pt}
  \includegraphics[width=0.90\textwidth]{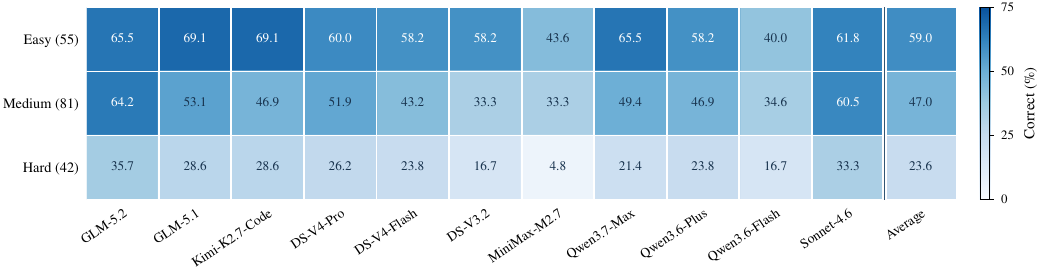}
  \captionof{figure}{Detailed \textsc{Correct} pass rates across difficulty levels
  for all 11 backbone models under OpenHands. The final column reports
  the average across models.}
  \label{fig:openhands-difficulty-heatmap}
  \vspace{4pt}
  \includegraphics[width=0.90\textwidth]{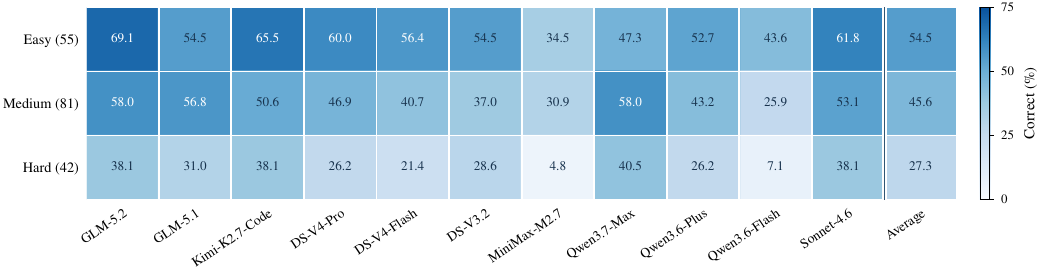}
  \captionof{figure}{Detailed \textsc{Correct} pass rates across difficulty levels
  for all 11 backbone models under Claude Code. The final column reports
  the average across models.}
  \label{fig:claude-difficulty-heatmap}
\end{figure*}

Table~\ref{tab:agent-usage} summarizes interaction turns and token consumption
under OpenHands and Claude Code. Under OpenHands, Qwen3.7-Max requires the
fewest turns and tokens per task, followed by Sonnet-4.6 and DeepSeek-V4-Pro
in average turn count. In contrast, DeepSeek-V3.2 uses 35.39 turns per task
on average, approximately 3.2 times that of Qwen3.7-Max. Under Claude Code,
Sonnet-4.6 requires the fewest turns and tokens per task, whereas
DeepSeek-V3.2 uses 35.73 turns per task on average, approximately 3.75 times
that of Sonnet-4.6.

Two patterns emerge from these statistics. First, token usage is strongly
right-skewed. A small subset of tasks accounts for disproportionately long
trajectories, typically when the agent repeatedly revises API use, geospatial
data handling, or output requirements. Second, interaction count alone does
not determine token consumption. The model-averaged turn counts are nearly
identical under OpenHands (19.36) and Claude Code (19.43), yet Claude Code
uses a median of 1.55 times as many tokens as OpenHands for the same backbone
model. Our analysis of the API logs indicates that this gap primarily arises
from Claude Code's larger initial context, which includes more framework
instructions and tool definitions. During multi-turn execution, these fixed
components and the growing trajectory history contribute to the input of
subsequent requests, increasing token usage even when interaction counts are
similar. Cross-framework differences in token consumption therefore reflect
both the number of interactions and the amount of context processed per
interaction.
The P95 statistics reinforce this pattern: under Claude Code,
Qwen3.6-Flash reaches 4,978.4k tokens, indicating that a few trajectories
are substantially more expensive than typical runs.

\subsection{Performance Across Difficulty Levels}
\label{app:agent-difficulty-results}

Figure~\ref{fig:openhands-difficulty-heatmap} reports \textsc{Correct}
pass rates across difficulty levels under OpenHands. Averaged across
the 11 models, the pass rate decreases from 59.0\% on easy tasks to
47.0\% on medium tasks and 23.6\% on hard tasks. GLM-5.2 performs best
on medium and hard tasks, while MiniMax-M2.7 shows the largest
easy-to-hard decline. Figure~\ref{fig:claude-difficulty-heatmap} presents the corresponding
results under Claude Code, with average pass rates of 54.5\%, 45.6\%,
and 27.3\% on easy, medium, and hard tasks, respectively. GLM-5.2 leads
on easy tasks and shares the best medium-task score with Qwen3.7-Max,
which performs best on hard tasks. Overall, the consistent performance
decline indicates that multistage workflows, stronger intermediate
dependencies, and specialized geospatial reasoning remain major
challenges across agent frameworks.
This aggregate decline is not strictly monotonic for every model: under
Claude Code, Qwen3.7-Max scores higher on medium than easy tasks. The
difficulty labels therefore characterize task groups holistically rather
than guaranteeing identical relative difficulty for every model.

\subsection{Performance Across Task Categories}
\label{app:agent-category-results}

\begin{figure*}[!t]
  \centering
  \includegraphics[width=\textwidth]{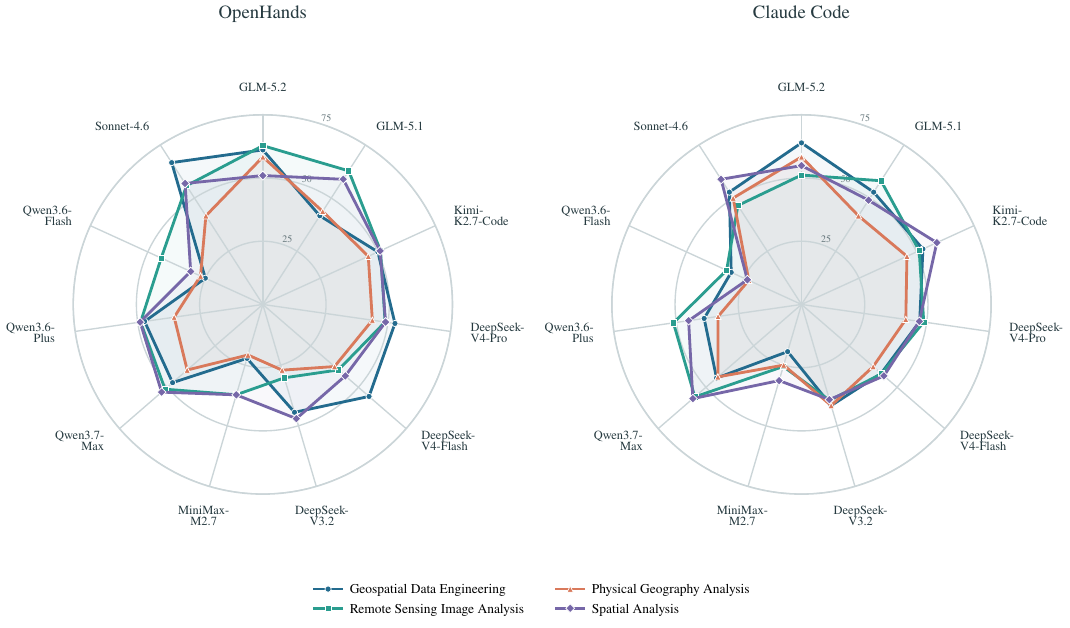}
  \caption{\textsc{Correct} pass rates across the four major task
  categories under OpenHands and Claude Code. Each spoke represents a
  backbone model, and the four colored profiles represent the task
  categories. Both panels use the same 0--75\% scale.}
  \label{fig:agent-category-radar}
\end{figure*}

Figure~\ref{fig:agent-category-radar} presents \textsc{Correct} pass
rates for the four major task categories under OpenHands and Claude
Code. Under OpenHands, the average pass rates for Geospatial Data
Engineering, Remote Sensing Image Analysis, Physical Geography Analysis,
and Spatial Analysis are 46.7\%, 48.4\%, 38.3\%, and 48.0\%,
respectively. Sonnet-4.6 leads on Geospatial Data Engineering, GLM-5.1
and GLM-5.2 tie on Remote Sensing Image Analysis, and GLM-5.2 and
GLM-5.1 perform best on Physical Geography Analysis and Spatial
Analysis, respectively. Under Claude Code, the corresponding average
pass rates are 44.2\%, 45.7\%, 40.2\%, and 46.2\%. GLM-5.2 leads on
Geospatial Data Engineering and Physical Geography Analysis, GLM-5.1
performs best on Remote Sensing Image Analysis, and Kimi-K2.7-Code and
Sonnet-4.6 tie on Spatial Analysis.
Model rankings also vary across categories and frameworks, indicating
that aggregate scores can obscure specialized strengths of particular
model--framework combinations.

Category differences may reflect both difficulty composition and
workflow characteristics. Physical Geography Analysis often involves
heterogeneous data, multistage spatial processing, and specialized
domain knowledge, where errors in data alignment, NoData handling, or
parameter settings can propagate to the final output. This may explain
its lowest average pass rate under both agent frameworks. In contrast,
Geospatial Data Engineering and some Spatial Analysis tasks rely more
on standardized operations and mature APIs. Because difficulty
distributions differ across categories, these differences cannot be
attributed solely to task domain.

\end{document}